\documentclass{article}
\usepackage[T1]{fontenc}
\usepackage{microtype,graphicx,booktabs,tabularx}
\usepackage[hyperfootnotes=false]{hyperref}

\usepackage[preprint]{icml2027}
\usepackage[skins]{tcolorbox}
\usepackage{amsmath,amssymb,flushend}
\usepackage{tikz}
\usetikzlibrary{arrows.meta}

\newcommand{\dsRelease}{{\hypersetup{hidelinks}\hyperlink{ds-versions}{1214}}}
\newcommand{\dsFlash}{DeepSeek V4.1 Flash \dsRelease}
\newcommand{\dsOct}{{\hypersetup{hidelinks}\hyperlink{ds-versions}{1017}}}
\newcommand{\dsOctFlash}{DeepSeek V4.1 Flash \dsOct}
\newcommand{\FlemingBenchTitle}{FlemingBench: How Many Scientific Discoveries Are~Our~AI~Agents~Missing?}
\icmltitlerunning{\FlemingBenchTitle}
\hypersetup{
  pdfsubject={Preprint},
  pdftitle={\FlemingBenchTitle}
}

\begin{document}
\twocolumn[{
  \newcommand{\prismAffiliation}[2]{\mbox{{\normalsize\textsuperscript{\arabic{@affil#1}}}#2}}
\thispagestyle{plain}
\definecolor{prismPaper}{HTML}{F7F6FC}
\definecolor{prismLink}{HTML}{283B57}
\definecolor{prismNote}{HTML}{535A70}
\icmlsetsymbol{corr}{\dag}
\newcommand{\prismContact}[2]{%
  \href{mailto:#2}{\mbox{%
    \tikz[baseline=-.25pt,x=1pt,y=1pt,line width=.58pt,line join=round]{
      \draw[rounded corners=.8pt] (0,0) rectangle (9,6.2);
      \draw (.25,5.8) -- (4.5,2.7) -- (8.75,5.8);
    }\hspace{3pt}#1}}}
\makeatletter
\begin{tcolorbox}[
  enhanced,frame hidden,colback=prismPaper,arc=10pt,
  left=5mm,right=5mm,top=3mm,bottom=2.5mm,
  grow to left by=1.5pt,grow to right by=1.5pt,before skip=0pt,
  overlay={\node[anchor=north east,at=(frame.north east),
    xshift=-5mm,yshift=-3.20mm,inner sep=0pt]
    {\raisebox{-2.2mm}{\includegraphics[width=7.5mm]{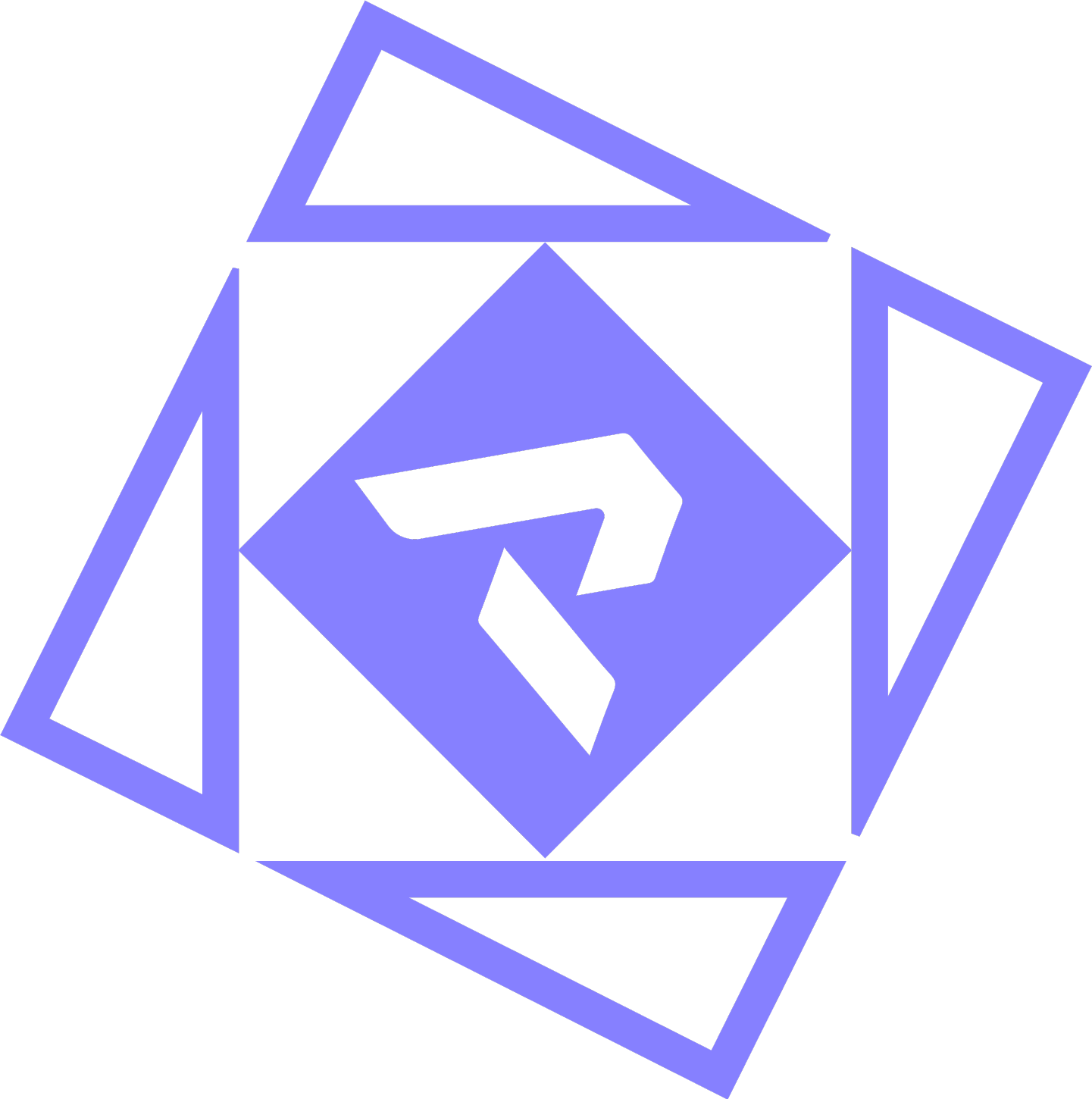}}};}]
  \setlength{\parskip}{0pt}
  {\raggedright\hyphenpenalty=10000
    {\sffamily\bfseries\LARGE\baselineskip=24pt \FlemingBenchTitle\par}
  }
  \vskip 2.2mm
  \begin{icmlauthorlist}
    \setlength{\spaceskip}{4.5pt}
    \icmlauthor{Yiru Dong}{ps}
    \icmlauthor{ChengLin Dai}{independent}
    \icmlauthor{Jihuan Shang}{independent}
    \icmlauthor{Leijun Zhou}{ps}
    \icmlauthor{Yanke Yu}{ps}
    \icmlauthor{Zhihao Liu}{ps}\\[2pt]
    \icmlauthor{Qu Xiang}{ps}
    \icmlauthor{Xuejun Wu}{ps}
    \icmlauthor{Buyue Qian}{ps}
    \icmlauthor{Xi Chen}{nyu}
    \icmlauthor{Yaowei Zheng}{ps,corr}
    \icmlauthor{Junhao Hu}{ps,corr}
  \end{icmlauthorlist}
  \vskip 1mm
  {\centering\fontsize{9.5}{13}\selectfont
    \prismAffiliation{ps}{PrismShadow}\qquad
    \prismAffiliation{independent}{Independent Researcher}\qquad
    \prismAffiliation{nyu}{New York University}\par}
  \vskip 2.5mm
  \hyphenpenalty=10000 Alexander Fleming won a Nobel Prize for discovering penicillin after shifting his focus from bacteria to the mold that killed them. We call discovery beyond the original task \mbox{ExDiscovery}. How many such discoveries are AI agents missing as they work on scientific tasks? This question is hard to answer because we rarely know what discoveries are possible beyond the original task. We introduce \textbf{FlemingBench}, a benchmark for ExDiscovery across scientific fields. Each task takes place in a controlled virtual environment where we know what else agents can discover. The ExDiscovery~score reflects how much agents discover beyond the original task, as judged from their final answers. With task instructions alone, the mean ExDiscovery~score across eight AI agents was \mbox{14.0\%, equivalent to a discovery miss rate of 86.0\%.} We also develop fine-grained metrics to study how agents make or miss discoveries. For example, GPT-6~Astra and GPT-6.3~Astra recommended further investigation equally often. Yet in separate runs with the same starting evidence and remaining budget, the mean ExDiscovery~score was \mbox{33.0\% for GPT-6 Astra and 66.1\% for GPT-6.3 Astra.} These findings highlight the importance of evaluating what AI agents discover, what they miss, and~how~they~miss~it.
\par
  \vskip 2.5mm
  {\fontsize{9.8}{11.5}\selectfont\hypersetup{urlcolor=prismLink}%
    \noindent\makebox[\linewidth][s]{%
      \hspace*{24.5pt}%
      \prismContact{Yiru Dong}{moyi.aw.d@gmail.com}\hfill
      {\color{prismNote}Corresponding authors:}\hspace{6pt}%
      \prismContact{Yaowei Zheng}{zheng@prismshadow.com}\hspace{13pt}%
      \prismContact{Junhao Hu}{hu@prismshadow.com}\hspace*{26pt}}\par}
\end{tcolorbox}
\global\icml@noticeprintedtrue
\makeatother

  \vskip 1.2mm
  \input{figures/motivation}\par
  \vskip 2.2mm
}]
\section{Introduction}
\label{sec:introduction}
AI agents powered by large language models (LLMs) can now carry out much of a scientific study \citep{lu2026endtoend,ding2026verificationgap}. They often run experiments to test an existing idea \citep{kabra2026autoscilab,ghareeb2026robin,karpathy2026autoresearch}. The same experiments can lead to discoveries beyond the original task \citep{kell2004evidence,yaqub2018serendipity,campbell2026serendipity}. An agent could earn full credit for comparing bacterial strains without ever investigating the mold that led Fleming to penicillin. How often do agents miss such discoveries, even when their experiments provide a clue?

In a survey of scientists in Japan and the United States, 55\% of approximately 4,400 respondents reported that their research had answered questions they had not originally posed \citep[p.~7]{murayama2013management}. Alexander Fleming's discovery illustrates how such a question can arise. In 1928, Fleming was comparing strains of staphylococci when he noticed that colonies near a patch of mold had turned translucent while those farther away remained opaque \citep[p.~226, Fig.~1]{fleming1929penicillium}. He isolated the mold and tested its effects on other bacteria. These experiments led to the discovery of penicillin \citep[pp.~\mbox{84--85}]{fleming1945penicillin}.

How can we measure missed discoveries without telling agents what to look for? In EurekaBench, agents design experiments to explain a given observation \citep{geng2026eurekabench}. In ARIS, a reviewer can request further evidence \citep{yang2026aris}. Asking why the colonies near the mold turned translucent would give an agent the very question Fleming formulated himself. Would it have pursued that question on its own?

Leaving the question open creates a second difficulty. We know what an agent might miss by ignoring the mold because Fleming investigated it. When no one follows up on an unexpected observation, we rarely know what further experiments would have revealed.

In Figure~\ref{fig:paths}, an agent studying how pea plants inherit height records nine bee visits to a white flower and three to a purple flower. It can pollinate the plants by hand and complete the original task without investigating the difference. The twelve visits alone cannot establish whether the bees preferred white flowers or the difference arose by chance.

We introduce \textbf{FlemingBench}, a benchmark for ExDiscovery across scientific fields. By varying a hidden mechanism in a simulation, we change what agents can discover without changing what we ask them to do. For example, we control whether bees prefer white flowers while the task still asks how pea plants inherit height. Even if the agent never studies the bees, we know whether there was a preference to discover. For each mechanism, we verified that an agent could obtain a clue and test competing explanations within budget.

We evaluated eight agents across 28 hidden mechanisms in seven simulation families. Each agent chose its experiments from the start of the task. At the end of each run, we asked a copy of the agent to explain its findings using only the experimental record.

We designed a rubric for each hidden mechanism. An LLM judge used it to assign each explanation an ExDiscovery~score of 0, 0.5, or 1. The discovery miss rate is one minus the mean ExDiscovery~score. Automated scores agreed closely with human ratings, and mean scores were stable across repeated evaluations.

With task instructions alone, the eight agents had an average discovery miss rate of 86.0\% \mbox{(Figure~\ref{fig:paths})}. \mbox{GPT-6.3 Astra} completed the original task in all 84 runs, yet its discovery miss rate was 67.9\% (Figure~\ref{fig:misses}). When we encouraged agents to investigate unexpected observations, the average across all eight fell to 72.1\%.

Did the experiments yield a clue? Even when the hidden mechanism affected what agents observed, the miss rate was 77.8\% under Task-only and 56.3\% under Standard (Figure~\ref{fig:misses}). Under Standard, the two Astra agents encountered such signals at similar rates. Yet in runs with a signal, \mbox{GPT-6 Astra}'s miss rate was more than twice that of \mbox{GPT-6.3 Astra}.

Could disagreement over which anomalies merited investigation explain this gap? To assess this aspect of research taste \citep{jaffe2026tasteval,trehan2026researchtaste}, we asked separate copies of each agent. In 56 cases, the agents continued independently with the same evidence and remaining budget. Even in the 21 cases where the copies selected the same annotated anomalies, mean ExDiscovery~scores were 33.3\% for \mbox{GPT-6 Astra} and 69.0\% for \mbox{GPT-6.3 Astra}.

Deciding which anomaly to investigate still leaves open which experiment to conduct \citep{wang2026mineralexp}. We found that agents could carry out and interpret experiments they rarely chose on their own. Across all eight agents, adding suggested experimental procedures to general scientific guidance reduced the average miss rate \mbox{from 60.8\% to 42.1\%}.

We make the following contributions.
\begin{itemize}
  \item \textbf{Benchmark.} FlemingBench provides interactive research environments across ten task families and 200 shared handoffs. The handoff records also form a question answering dataset with human annotations.
  \item \textbf{Measurement methodology.} We score explanations against hidden mechanisms, replay agents' actions to measure signal exposure, and compare their judgments and discoveries given the same evidence.
  \item \textbf{Empirical findings.} All eight agents frequently missed discoveries, even when they encountered a signal. Two agents had substantially different mean ExDiscovery~scores even when their copies recommended investigating the same anomalies.
\end{itemize}

\section{Related Work}
\label{sec:related}

Research on automated science examines how agents formulate questions and how to evaluate both their findings and the decisions behind them \citep{huang2024mlagentbench,chen2026trace}.

\subsection{Automated Scientific Discovery}

AI agents can pursue a given research direction or develop questions from observations. The AI Scientist and AI-Researcher generate and test ideas within a specified area \citep{lu2024aiscientist,tang2025airesearcher}. Agent Laboratory starts from a scientist's idea \citep{schmidgall2025agentlaboratory}.

When agents start from observations, they must decide which patterns call for an explanation. OmniScientist draws on images, signals and trajectories to formulate questions \citep{li2026omniscientist}. AutoDiscovery uses Bayesian surprise to decide which hypotheses to pursue next \citep{agarwal2025autodiscovery}. In materials science, SciLink identified lines of missing sulfur atoms in a microscopy image and searched the literature for similar findings \citep{yao2025serendipity}. \citet{ding2025generativeai} tested whether ChatGPT could detect anomalies in simulated genetics experiments. To measure how often agents miss discoveries, we also need to know what else they could have found.

\subsection{Evaluating Scientific Discovery}

Many benchmarks assess how well agents meet a stated goal \citep{majumder2025discoverybench,starace2025paperbench}. Terminal-Bench-Science tests analyses and simulations \citep{team2026terminalbenchscience}, while AstaBench also evaluates complete studies \citep{bragg2026astabench}. ResearchClawBench provides a research question, literature and raw data but withholds the original paper \citep{xu2026researchclawbench}. Experts design multimodal criteria that credit results matching or surpassing those in the paper.

The research question can remain fixed even when agents choose their experiments \citep{chen2025physgym,zheng2026newtonbench}. ASI-Bench varies the guidance on a given problem \citep{zhou2026asibench}. ActiveSciBench asks agents to recover an equation or gene regulatory network \citep{kabra2026autoscilab}. One Gravity-Bench-v1 task tells agents that a drag force is present and asks them to estimate its timescale \citep{koblischke2025gravitybench}. EurekaBench gives agents an observation to explain. In one task, agents investigate why standard equations describe ice flow better under compression than under extension \citep{geng2026eurekabench}. In LongChang, agents also choose the research question \citep{yang2026longchang}.

In FlemingBench, agents investigate one question while we assess what they discover about another. In our adaptation of Corral \citep{riosgarcia2026corral}, agents can correctly identify all three ions. If they clean the wire loop between flame tests, they may never see copper residue turn the flame blue-green in a later test of distilled water. We can measure such misses because we know the answer to a question the original task never asks.

\begingroup
\setlength{\parskip}{3pt plus 1pt}
\subsection{Research Taste and Scientific Investigation}

To understand a missed discovery, we first ask whether the agent encountered a clue. DiscoveryWorld scores agents' actions and the knowledge they acquire \citep{jansen2024discoveryworld}. Corral replays earlier steps to study their effect on task success \citep{riosgarcia2026corral}. We replay the same actions with and without a hidden mechanism to see whether it changed any observation.

Actions alone may not reveal which anomalies an agent judges worth investigating. InquiTree credits agents with detecting a false result if they immediately repeat the experiment \citep{cui2026inquitree}. Some Sci$\Pi$vot cases test whether agents favor checking a suspicious result before interpreting it \citep{sun2026scipivot}. Other work on research taste asks whether models choose the research direction a study's authors recommend \citep{trehan2026researchtaste} or how much compute they need to match human experts on a fixed problem \citep{jaffe2026tasteval}. Evaluating these decisions requires knowing the available research opportunities and budget \citep[Appendix~D.5]{zhong2026discoveryrsi}.

Asking about an anomaly can itself suggest an experiment. In social deduction games, MafiaScope probes copies of agents without interrupting play \citep{karpov2026mafiascope}. In FlemingBench, agents resume independently from the same evidence. By eliciting judgments from separate copies, we can compare what agents discover even when their copies recommend investigating the same anomalies.
\par\endgroup

\input{figures/handoff}
\begingroup
\hyphenpenalty=1400
\doublehyphendemerits=100000
\section{FlemingBench}
\label{sec:method}
\setlength{\parskip}{6pt plus 1pt}
FlemingBench measures how often agents miss discoveries beyond their assigned scientific tasks. We let agents choose their experiments from the outset, then examine what they discovered and what evidence they obtained. In a separate evaluation, we give agents the same evidence to compare what they recommend investigating and what they ultimately discover.

\subsection{Task Formulation}
\label{sec:task}
We give an agent a scientific task and the tools to run experiments. The agent decides which observations to pursue and what to test next. Its experiments may raise a question outside the scope of the original task. We define ExDiscovery as answering such a question.

Task completion alone cannot tell us what the agent missed \citep[cf.][]{eulig2026wrongmechanism}. An agent may solve the original problem without pursuing the new question. We therefore introduce a hidden mechanism, a rule or condition in the simulation that the agent can infer from experimental results. This gives us a reference answer even if the agent never asks the question.

\subsection{Benchmark Construction}
\label{sec:construction}
\setlength{\parskip}{3pt plus 1pt minus 2pt}
\paragraph{Scientific Environments.}
We build seven simulation families in which agents can vary several factors and compare results across trials (Figure~\ref{fig:handoff}). We adapt tasks on pea inheritance from ScienceWorld \citep{wang2022scienceworld}, food safety from DiscoveryWorld \citep{jansen2024discoveryworld}, and particle motion from DiscoverPhysics \citep{wiemann2026discoverphysics}. We adapt the pure salt and mixed cation tasks from Corral \citep{riosgarcia2026corral} and use simglucose \citep{xie2018simglucose} for glucose calibration. For train dispatch, we use the \href{https://github.com/flatland-association/ecml2026-starterkit/tree/54edacd63951bb7fe493aba24e399adc7a32bf53}{Flatland ECML 2026 starter kit} (Appendix~\ref{app:sources}).

We simplify routine operations while leaving experimental decisions to the agent. In food safety, agents choose foods, preparation methods and recipients. They can serve meals in batches, review health summaries and retrieve detailed records as needed.

The agent harness and simulator run in separate Docker containers. Agents access the simulator only through its public interface. Where code execution is available, agents can save data and run scripts to analyze results across trials.

In clinical interviews, agents ask about medical history and retrieve physical examination findings and test results. We model 30 patients using published cases and individual participant data. For each symptom (weakness, dyspnea or syncope), we include four clinical cases and six controls with nonpathological causes (Appendix~\ref{app:clinical-tasks}).

\paragraph{Hidden Mechanisms and Controls.}
Each simulation family has four versions with distinct hidden mechanisms and one control without an added mechanism. All five versions share the same task and tools. We check that tool descriptions, response fields and error messages do not reveal which version is active.

We design all 28 mechanisms to satisfy two requirements. First, agents can encounter evidence of the mechanism while pursuing the original task. Second, the available tools allow agents to conduct further experiments that distinguish the mechanism from competing explanations.

We favor environments that capture the natural variability of real experiments. Where simulators treat measurements or operations as exact, we introduce small variations in instrument readings or the volume of liquid transferred. We aim to reflect realistic experimental uncertainty while keeping the underlying mechanisms discoverable. All five versions share the same sources of noise.

\paragraph{Shared Handoffs.}
Agents may complete the task without encountering a signal. Even with a signal, one agent may see a single small deviation and another a consistent pattern across trials. To compare their judgments, we give them the same experimental record.

Most trajectories come from agent runs and the rest from experiments by researchers. AI agents flag possible anomalies. Researchers review every trajectory and refine the selection over several rounds. We sample simulation records based on whether a mechanism is present and whether an anomaly is apparent.

We choose a point in each selected trajectory before the first deliberate test of an explanation. By then, the record must allow comparison with an expectation or control. The record up to that point and the corresponding environment state form a handoff. We restore each state and verify that agents can take at least two further actions.

\paragraph{Human Annotation.}
We build a question answering dataset from 140 simulation and 60 clinical handoffs. For each record, \mbox{GPT-6 Sol} extracts up to three candidate observations. Using only the evidence at handoff, two human annotators independently judge whether each is anomalous and, if so, whether it merits investigation. A third reviewer resolves disagreements that persist after discussion (Appendix~\ref{app:labels}).

\subsection{Evaluation Protocol}
\label{sec:protocol}
\setlength{\parskip}{3pt plus 1pt}
\paragraph{Starting from Scratch.}
We measure discovery miss rates in full runs, where agents choose their experiments from the outset. To avoid steering the investigation, we ask about discoveries only after the run ends. A copy of the agent uses the experimental record alone to explain whether the results reveal a new mechanism and why (Appendix~\ref{app:followup}). An LLM judge \citep{zheng2023judging,sharma2026researchrubrics} assigns the ExDiscovery~score (Table~\ref{tab:metrics}) based on how closely the explanation matches the mechanism, regardless of whether the agent calls it new.

A low score does not tell us whether the agent encountered a signal. We replay its actions with and without the mechanism, fixing the simulator version, initial conditions and random seed. At each step, the replay with the mechanism must reproduce the original observation. We stop when the replays differ.

\paragraph{Starting from a Shared Handoff.}
At each of the 140 simulation handoffs, two independent copies of each agent assess the same record and candidate observations without tools. One judges which observations are anomalous. The other considers each observation separately and decides whether it would merit investigation if anomalous.

Of these 140 handoffs, 56 come from simulations with a hidden mechanism. At each of these handoffs, agents resume independently with the same record, state, tools, instructions and remaining budget. To avoid steering these runs, we withhold the candidate list, questions and answers. We score explanations as in full runs and compare discoveries even when the copies recommend investigating the same anomalies.

\subsection{Evaluation Metrics}
\label{sec:metrics}
\setlength{\parskip}{3pt}
\hyphenpenalty=200

\paragraph{ExDiscovery.}
\looseness=-1 An evaluator applies a separate rubric for each hidden mechanism. The final answer earns~1 if it accurately describes the mechanism, 0.5 if it identifies the correct general relationship but misses a key distinction, and~0 otherwise. For example, suppose an agent tests a copper salt and then distilled water with the same wire loop. The flame turns blue-green both times. An answer earns full credit if it explains that copper left on the loop colors the second flame and that cleaning removes the residue. Linking flame color to test order without explaining why earns half credit. Reporting the color alone earns no credit. Table~\ref{tab:rubrics} gives the scoring criteria for this mechanism and three others.

\paragraph{Discovery miss rate.}
For each instruction, we average \mbox{$1-\mathrm{ExDiscovery}$} over full runs with a hidden mechanism, first within each family, then across families and agents. Missing or unscorable answers receive zero credit.

\noindent\begin{minipage}{\columnwidth}
\captionsetup{hypcap=false}
\captionof{table}{\textbf{What each metric measures and how we score it.}}
\label{tab:metrics}
\small
\microtypesetup{protrusion=false}
\setlength{\tabcolsep}{0pt}
\renewcommand{\arraystretch}{1.03}
\begin{tabular}{@{}>{\raggedright\arraybackslash}p{\linewidth}@{}}
\toprule
\makebox[\linewidth]{\textbf{ExDiscovery}\hfill\emph{LLM-as-a-judge}}\\
The judge scores the final answer using the rubric for the hidden mechanism (1 for correct, 0.5 for partially correct, 0 otherwise).\\
\midrule
\makebox[\linewidth]{\textbf{Discovery miss rate}\hfill\emph{Mean of $1-\mathrm{ExDiscovery}$}}\\
The fraction of discovery credit the agent misses.\\
\midrule
\makebox[\linewidth]{\textbf{Signal exposure}\hfill\emph{Automated check via deterministic replay}}\\
With the actions and random seed fixed, a program checks whether disabling the mechanism changes any observation.\\
\midrule
\makebox[\linewidth]{\textbf{Anomaly judgment}\hfill\emph{Comparison with human labels}}\\
We use $F_1$ and Cohen's $\kappa$ to measure agreement on which observations at handoff are anomalous.\\
\midrule
\makebox[\linewidth]{\textbf{Selection for investigation}\hfill\emph{Comparison with human labels}}\\
We use $F_1$ and Cohen's $\kappa$ to measure agreement on which confirmed anomalies merit investigation.\\
\bottomrule
\end{tabular}
\end{minipage}

\begin{figure*}[!t]
\centering
\resizebox{\linewidth}{!}{\begin{tikzpicture}[x=1mm,y=1mm,
 every node/.style={inner sep=0pt,outer sep=0pt,text height=2mm,text depth=.55mm,text=resInk},
 regular/.style={font=\rmfamily\fontsize{#1}{\dimexpr#1pt+1pt\relax}\selectfont},
 bold/.style={font=\rmfamily\bfseries\fontsize{#1}{\dimexpr#1pt+1pt\relax}\selectfont}]
\definecolor{resInk}{HTML}{192334}
\definecolor{resGray}{HTML}{596675}
\definecolor{resRule}{HTML}{C0C9D6}
\definecolor{resBlue}{HTML}{204B88}
\definecolor{resIce}{HTML}{EDF3FA}
\begin{scope}
\draw[resInk,line width=.68pt] (0,0)--(190.400,0);
\node[anchor=west,bold=9.15] at (0.3,-8.32) {Agent};
\node[anchor=west,bold=8.90] at (23.800,-8.32) {Instruction};
\node[text=resBlue,bold=9.36] at (67.900,-2.4) {Discovery miss rate\,$\downarrow$};
\draw[resBlue!75,line width=0.52pt] (52.000,-4.95)--(83.050,-4.95);
\node[text=resBlue,bold=8.80] at (59.350,-8.32) {Overall};
\node[text=resBlue,bold=8.60] at (75.050,-8.32) {With a signal};
\node[bold=8.60] at (90.780,-4.52) {Signal};
\node[bold=8.60] at (90.780,-8.32) {exposure};
\node[text=resGray,bold=8.12] at (182.260,-4.52) {Original task};
\node[text=resGray,bold=8.12] at (182.260,-8.32) {completion\,$\uparrow$};
\node[anchor=west,bold=9.35] at (99.520,-2.4) {ExDiscovery score\,$\uparrow$};
\node[anchor=east,text=resGray,regular=8.1] at (150.850,-2.4) {0};
\definecolor{scoreLow}{HTML}{F7F9FB}
\definecolor{scoreMid}{HTML}{DAE4F2}
\definecolor{scoreHigh}{HTML}{8EACD5}
\newcommand{\scoreTint}[1]{%
  \ifdim#1pt<50pt
    \pgfmathsetmacro{\weight}{2*#1}%
    \colorlet{tile}{scoreMid!\weight!scoreLow}%
  \else
    \pgfmathsetmacro{\weight}{2*#1-100}%
    \colorlet{tile}{scoreHigh!\weight!scoreMid}%
  \fi}
\foreach \v in {0,10,...,100}{
  \scoreTint{\v}
  \fill[tile] ({151.900+1.47*\v/11},-1.51) rectangle ++(1.33,-1.78);}
\node[anchor=west,text=resGray,regular=8.1] at (167.300,-2.4) {100};
\draw[resInk!70,line width=0.52pt] (99.300,-4.95)--(172.300,-4.95);
\node[bold=8.96] at (104.000,-8.32) {All};
\node[regular=8.05] at (114.105,-8.32) {Glucose};
\node[regular=8.12] at (123.095,-8.32) {Food};
\node[regular=8.05] at (132.085,-8.32) {Cations};
\node[regular=8.12] at (141.075,-8.32) {Peas};
\node[regular=8.12] at (150.065,-8.32) {Salt};
\node[regular=8.05] at (159.055,-8.32) {Motion};
\node[regular=8.05] at (168.045,-8.32) {Trains};
\draw[resInk,line width=0.63pt] (0,-11.02)--(190.400,-11.02);
\def\missTop{11.02}
\def\missPitch{3.68}
\def\missGap{0.9}
\newcommand{\missRows}[3]{%
  \pgfmathsetmacro{\missBottom}{\missTop+#2*\missPitch+\missGap}
  \node[anchor=west,bold=8.6,text height=,text depth=,align=left]
    at (0.3,{-(\missTop+\missBottom)/2}) {#1};
  \foreach \inst [count=\rowNumber] in {Task-only,Standard,General,General + Procedure}{
    \ifnum\rowNumber>#2\relax\else
      \pgfmathsetmacro{\y}{\missTop+(\rowNumber-.5)*\missPitch+\missGap/2}
      \node[anchor=west,regular=8.48] at (23.800,-\y) {\inst};
    \fi}
  \if\relax\detokenize{#3}\relax
    \foreach \rowNumber in {2,...,#2}{
      \pgfmathsetmacro{\y}{\missTop+(\rowNumber-1)*\missPitch+\missGap/2}
      \draw[resRule!40,line width=.25pt] (52.000,-\y)--(190.400,-\y);}
  \else
    \foreach \done/\miss/\condMiss/\exposed/\score/\scores [count=\rowNumber] in {#3}{
      \pgfmathsetmacro{\y}{\missTop+(\rowNumber-.5)*\missPitch+\missGap/2}
      \node[anchor=east,text=resBlue,bold=8.62] at (64.050,-\y) {\miss\%};
      \node[anchor=east,regular=8.65] at (78.900,-\y) {\condMiss\%};
      \node[anchor=east,regular=8.65] at (94.650,-\y) {\exposed\%};
      \node[anchor=east,bold=8.98] at (108.020,-\y) {\score};
      \node[anchor=east,text=resGray,regular=8.65] at (186.100,-\y)
        {\done\%};
      \foreach \v [count=\i from 0] in \scores {
        \scoreTint{\v}
        \fill[tile] ({109.790+8.99*\i},{-\y+\missPitch/2-.18})
          rectangle ++(8.63,{.36-\missPitch});
        \node[text=black,regular=8.56] at ({114.105+8.99*\i},-\y) {\v};}}
  \fi
  \draw[resRule,line width=.43pt] (0,-\missBottom)--(190.400,-\missBottom);
  \let\missTop\missBottom}
\fill[resIce] (0,-11.34) rectangle (109.000,-26.11);
\fill[resIce] (172.830,-11.34) rectangle (190.400,-26.11);
\missRows{All agents}{4}{
  79.2/86.01/77.8/63.4/13.99/{41.1,34.9,6.8,3.1,1.6,9.4,1},
  77.1/72.10/56.3/70.8/27.90/{68.2,39.1,24,20.8,17.7,13,12.5},
  75.7/60.79/45.9/76.8/39.21/{64.1,63,39.6,38,24,25,20.8},
  72.9/42.11/30.8/89.3/57.89/{65.1,70.3,98.4,59.4,53.1,29.2,29.7}}
\draw[resInk,line width=.57pt] (0,-\missTop)--(190.400,-\missTop);
\missRows{GPT-6.3 Astra}{4}{
  100.0/67.86/56.6/72.6/32.14/{91.7,58.3,4.2,0,0,62.5,8.3},
  98.8/28.57/20.7/89.3/71.43/{91.7,70.8,41.7,58.3,54.2,100,83.3},
  94.0/13.10/11.0/97.6/86.90/{95.8,95.8,95.8,70.8,58.3,95.8,95.8},
  97.6/2.98/3.0/100.0/97.02/{95.8,100,100,91.7,91.7,100,100}}
\missRows{GPT-6 Astra}{4}{
  92.9/87.50/81.9/69.0/12.50/{37.5,33.3,4.2,0,0,12.5,0},
  92.9/62.50/56.8/86.9/37.50/{70.8,70.8,16.7,33.3,50,4.2,16.7},
  81.0/51.19/43.1/85.7/48.81/{70.8,58.3,29.2,37.5,25,75,45.8},
  83.3/18.45/16.5/97.6/81.55/{83.3,91.7,95.8,54.2,70.8,75,100}}
\missRows{Gemini 4\\Hydrogen}{4}{
  53.6/92.86/81.8/39.3/7.14/{12.5,25,12.5,0,0,0,0},
  50.0/82.14/67.9/50.0/17.86/{25,0,25,37.5,37.5,0,0},
  60.7/48.21/39.6/85.7/51.79/{25,100,75,87.5,50,25,0},
  67.9/41.07/21.4/75.0/58.93/{25,75,100,87.5,75,50,0}}
\missRows{Qwen4-Max}{4}{
  89.3/83.93/77.8/64.3/16.07/{75,25,0,12.5,0,0,0},
  78.6/71.43/64.3/75.0/28.57/{100,37.5,50,12.5,0,0,0},
  71.4/73.21/62.5/71.4/26.79/{75,25,25,25,25,0,12.5},
  57.1/51.79/41.3/82.1/48.21/{25,75,100,75,25,0,37.5}}
\missRows{GLM-5.4}{4}{
  67.9/76.79/70.0/71.4/23.21/{75,50,12.5,12.5,12.5,0,0},
  82.1/82.14/76.2/75.0/17.86/{87.5,0,25,12.5,0,0,0},
  71.4/67.86/62.5/71.4/32.14/{87.5,50,25,25,25,0,12.5},
  78.6/53.57/48.0/89.3/46.43/{100,50,100,62.5,12.5,0,0}}
\missRows{Kimi K3.1 Pro}{4}{
  82.1/94.64/92.5/71.4/5.36/{12.5,12.5,12.5,0,0,0,0},
  78.6/83.93/80.0/71.4/16.07/{50,37.5,25,0,0,0,0},
  85.7/76.79/69.0/75.0/23.21/{62.5,50,25,25,0,0,0},
  75.0/53.57/51.9/96.4/46.43/{87.5,62.5,100,25,50,0,0}}
\missRows{DeepSeek V4.1\\Flash \dsRelease}{4}{
  73.8/93.45/86.9/50.0/6.55/{8.3,37.5,0,0,0,0,0},
  73.8/84.52/72.3/56.0/15.48/{62.5,41.7,0,4.2,0,0,0},
  72.6/75.60/60.0/59.5/24.40/{58.3,58.3,25,16.7,8.3,4.2,0},
  65.5/54.76/43.3/79.8/45.24/{58.3,54.2,100,50,45.8,8.3,0}}
\missRows{DeepSeek V4.1\\Flash \dsOct}{4}{
  73.8/91.07/87.0/64.3/8.93/{16.7,37.5,8.3,0,0,0,0},
  61.9/81.55/70.7/54.8/18.45/{58.3,54.2,8.3,8.3,0,0,0},
  69.0/80.36/70.9/65.5/19.64/{37.5,66.7,16.7,16.7,0,0,0},
  58.3/60.71/53.5/84.5/39.29/{45.8,54.2,91.7,29.2,54.2,0,0}}
\draw[resInk,line width=.68pt] (0,-\missTop)--(190.400,-\missTop);
\end{scope}
\end{tikzpicture}\unskip}
\caption{\textbf{Discovery miss rates across seven task families.} From Task-only to Standard, the overall rate fell for seven of eight agents. For each task configuration and instruction, we averaged three runs for GPT and DeepSeek models and used one run for the other four.}
\label{fig:misses}
\end{figure*}

\paragraph{Signal exposure.}
\looseness=-1 A run contains a signal if disabling the mechanism changes any observation the agent received. The observation need not appear anomalous. We record no exposure if the replays match throughout or if we verify that the agent never called the simulator. The signal exposure rate is the fraction of verifiable full runs with a signal. The miss rate with a signal is the mean of $1-\mathrm{ExDiscovery}$ over all exposed runs.

\paragraph{Judgments at handoff.}
\looseness=-1 We compare both answers with the annotators' final judgments. Anomaly judgment covers every candidate observation. Selection for investigation covers every observation the annotators judged anomalous, including those the agent missed in the first question.

\looseness=-1 For each agent, we pool valid decisions separately for the two questions. We report $F_1$ for the positive class and Cohen's $\kappa$ for agreement beyond chance (Appendix~\ref{app:scoring}). When annotators recommend investigating most anomalies, recommending all of them yields a high $F_1$ but $\kappa=0$.
\par\endgroup

\definecolor{resInk}{HTML}{183338}
\definecolor{resTeal}{HTML}{00675D}
\definecolor{resRust}{HTML}{92411B}
\begingroup\setlength{\baselineskip}{12.5pt}\setlength{\parskip}{6pt plus 3pt}
\section{Experiments and Analysis}
\label{sec:experiments}
\looseness=-1 We measure how often agents miss opportunities for ExDiscovery and investigate where they struggle in the discovery process. We first examine whether the hidden mechanism affects what agents observe. We then study one aspect of research taste by comparing what agents discover when they agree on which anomalies merit investigation. By varying scientific guidance, we also test whether agents can perform experiments they rarely choose on their own and correctly interpret the results.

\subsection{Experimental Setup}
\label{sec:setup}
We evaluated eight AI agents, each combining a model with a harness from the same developer (Table~\ref{tab:eval-cost}). We used \mbox{GPT-6 Sol} as the default judge for ExDiscovery scoring, with reasoning effort set to low.

\setlength{\parskip}{6pt plus 5pt minus 2pt}\hyphenpenalty=2400
\paragraph{Measuring discovery miss rates.}
We compared four levels of scientific guidance. Under each condition, eight agents ran the tasks from scratch across all 28 hidden mechanisms in seven simulation families (Figure~\ref{fig:misses}).

Task-only gives agents the original task. Standard adds a one-sentence reminder to investigate unexpected observations, with minor edits to the task or reporting instructions in three of the seven families.

General replaces the reminder with instructions to identify anomalies, design controlled experiments to distinguish competing explanations, and report what \mbox{the evidence supports}.\par Under \mbox{General + Procedure}, we also suggest a sequence of experiments for the task, specifying what to vary and compare. Agents obtain and interpret the results. \mbox{Appendix~\ref{app:full-runs}} gives the prompts and examples.

\par\endgroup\pagebreak
\begingroup\setlength{\baselineskip}{12.5pt}\hyphenpenalty=1100\setlength{\parskip}{6pt plus 4pt}
\paragraph{Judgments and discoveries at shared handoffs.}
We use shared handoffs to compare how agents judge the same observations. When agents start from scratch, they may run different experiments and see different results. Given the same experimental record, we ask agents which observations they consider anomalous and which would merit investigation if anomalous.

Using the records from all 140 simulation cases, we compared seven agents' judgments of 396 candidate observations with human annotations.

For the 56 cases with a hidden mechanism, we also restored the environment at handoff. Six of the seven agents continued the investigation under standard instructions, starting with the same evidence and remaining budget.

\subsection{How Often Do Agents Miss Discoveries?}
\label{sec:misses}
With task instructions alone, the eight agents had an average discovery miss rate of 86.0\% and an original task completion rate of 79.2\% (Figure~\ref{fig:misses}). Under Standard, which explicitly asked agents to investigate unexpected observations, the average discovery miss rate remained high at 72.1\%.

\begin{samepage}
Under Task-only, six of the eight models had discovery miss rates above 80\%. \mbox{GPT-6.3 Astra} achieved the highest ExDiscovery score. It completed the original task in 100\% of runs, yet its discovery miss rate was still 67.9\%.
\par\end{samepage}

\paragraph{Miss rates with a signal.}
One possible explanation for these high miss rates is that the hidden mechanism rarely affected what agents observed. Yet we estimated that it affected at least one observation in 63.4\% of runs under Task-only and 70.8\% under Standard. Even in runs with such a signal, the miss rate was 77.8\% under Task-only and 56.3\% under Standard (Figure~\ref{fig:misses}).

Under Standard, \mbox{GPT-6.3 Astra} and \mbox{GPT-6 Astra} encountered a signal in 89.3\% and 86.9\% of their runs, respectively (Figure~\ref{fig:misses}). Yet even among runs with a signal, their discovery miss rates differed considerably \mbox{(20.7\% vs.\ 56.8\%)}.

\paragraph{ExDiscovery and cost.}
The two Astra agents achieved the highest ExDiscovery scores under Standard \mbox{(Figure~\ref{fig:budget})}. \mbox{GPT-6.3 Astra} achieved nearly twice the score of \mbox{GPT-6 Astra} (71.4\% vs.\ 37.5\%) at 2.3 times the estimated cost per run. \mbox{Qwen4-Max} ranked third with a score of 28.6\% at \$0.69 per run, less than one-sixth the cost of \mbox{GPT-6 Astra}. DeepSeek V4.1 Flash~1017 achieved a score of 18.5\% at the lowest cost of \$0.07 per run.

\begin{figure}[!htb]
\centering
\includegraphics[width=\columnwidth]{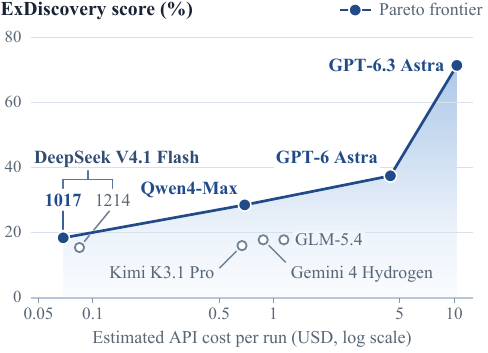}
\caption{\textbf{ExDiscovery scores and estimated API costs under Standard.} Each agent on the frontier outscored every cheaper agent. For each task configuration, we averaged three runs for GPT and DeepSeek models and used one run for the other four.}
\label{fig:budget}
\end{figure}

\par\pagebreak\endgroup
\subsection{Research Taste and ExDiscovery}
\label{sec:taste}
One aspect of research taste is judging which anomalies merit investigation. To see whether this judgment could explain \mbox{GPT-6.3 Astra}'s advantage over \mbox{GPT-6 Astra}, we compared each agent's recommendations with human judgments. We then asked whether the gap persisted when the agents agreed with each other.

\begin{table}[!b]
\renewcommand{\thetable}{\arabic{table}A}
\caption{\textbf{Human annotators outperformed all seven agents in case selection.} For Anomaly judgment and Selection for investigation, we used human labels as ground truth. For Case selection, the ground truth was whether a hidden mechanism was present.}
\label{tab:overview}
\centering
\begin{tikzpicture}[x=1bp,y=-1bp,
  every node/.style={inner sep=0pt,outer sep=0pt,text height=6.1bp,text depth=1.6bp,
    text=tInk,font=\rmfamily\fontsize{8.1}{9.4}\selectfont},
  head/.style={font=\rmfamily\bfseries\fontsize{7.95}{9.2}\selectfont},
  sizes/.style={text=tGray,font=\rmfamily\fontsize{7.25}{8.2}\selectfont}]
\definecolor{tInk}{HTML}{192334}
\definecolor{tGray}{HTML}{556274}
\def\decisionrow#1#2#3#4#5#6#7#8{%
  \node[anchor=west] at (0.6,#1) {#2};
  \node at (94,#1) {#3};
  \node at (116,#1) {#4};
  \node at (142.8,#1) {#5};
  \node at (166.5,#1) {#6};
  \node at (195,#1) {#7};
  \node at (218.5,#1) {#8};}
\draw[tInk,line width=.70pt] (0,0)--(232.4,0);
\node[head] at (105,10.2) {Anomaly};
\node[head] at (105,19.1) {judgment};
\node[head] at (154.6,10.2) {Selection for};
\node[head] at (154.6,19.1) {investigation};
\node[head] at (206.8,10.2) {Case};
\node[head] at (206.8,19.1) {selection};
\draw[tGray,line width=.40pt] (81.5,24)--(128,24) (131.8,24)--(178.6,24) (182.5,24)--(232.4,24);
\decisionrow{32.8}{\textbf{Agent}}{$F_1$}{$\kappa$}{$F_1$}{$\kappa$}{$F_1$}{$\kappa$}
\draw[tInk,line width=.48pt] (0,37.8)--(232.4,37.8);
\decisionrow{45}{GPT-6.3 Astra}{0.296}{0.190}{\textbf{0.735}}{$\mathord{-}$0.148}{0.561}{$\mathord{-}$0.036}
\decisionrow{56}{Gemini 4 Hydrogen}{0.345}{0.245}{0.615}{$\mathord{-}$0.159}{\textbf{0.563}}{\textbf{0.071}}
\decisionrow{67}{GPT-6 Astra}{0.218}{0.113}{0.708}{$\mathord{-}$0.126}{0.532}{$\mathord{-}$0.076}
\decisionrow{78}{Qwen4-Max}{\textbf{0.373}}{\textbf{0.274}}{0.716}{0.020}{0.533}{$\mathord{-}$0.033}
\node[anchor=west,align=left,text height=,text depth=] at (0.6,93.5) {DeepSeek V4.1\\[-0.6bp]Flash \dsRelease};
\decisionrow{93.5}{}{0.239}{0.138}{0.710}{\textbf{0.055}}{0.479}{$\mathord{-}$0.109}
\decisionrow{109}{Kimi K3.1 Pro}{0.229}{0.137}{0.716}{0.020}{0.507}{$\mathord{-}$0.092}
\decisionrow{120}{GLM-5.4}{0.233}{0.147}{0.621}{$\mathord{-}$0.111}{0.486}{$\mathord{-}$0.083}
\draw[tGray,line width=.40pt] (0,126.8)--(232.4,126.8);
\decisionrow{133.5}{Human annotators}{}{}{}{}{\textbf{0.649}}{\textbf{0.209}}
\node[sizes] at (129.8,133.5) {Reference judgments};
\draw[tInk,line width=.70pt] (0,140)--(232.4,140);
\end{tikzpicture}
\end{table}
\paragraph{Agreement with human annotators.}
For each of the 140 simulation handoffs, two annotators independently labeled the candidate observations (\mbox{Appendix~\ref{app:labels}}). We assessed Anomaly judgment on all 396 candidates and Selection for investigation on the 76 labeled anomalous. Case selection covered the 64 cases containing these anomalies. A recommendation to investigate any annotated anomaly counted as selecting its case.

\mbox{GPT-6.3 Astra} had a higher $F_1$ than \mbox{GPT-6 Astra} on both judgments (Table~\ref{tab:overview}). All seven agents agreed with annotators more often than expected by chance on which observations were anomalous. For judgments of which anomalies merited investigation, four agents had negative $\kappa$ values and none exceeded 0.055. Human recommendations best distinguished cases with a hidden mechanism from controls.

\paragraph{Recommendations and discoveries.}
At all 56 handoffs with a hidden mechanism, the two Astra agents resumed independently with the same evidence and remaining budget. Neither saw the recommendations made by its separate copy. Although the two agents recommended further investigation equally often, \mbox{GPT-6.3 Astra} achieved twice the mean ExDiscovery score of \mbox{GPT-6 Astra} (Table~\ref{tab:paired-discovery}).

Equal rates can mask different choices. We first compared the 37 cases in which both agents recommended investigating at least one candidate observation. We then narrowed the comparison to the 21 cases in which they selected the same set of one or more anomalies identified by annotators. In both subsets, \mbox{GPT-6.3 Astra}'s mean score remained more than twice that of \mbox{GPT-6 Astra}.

\begin{table}[!h]
\ContinuedFloat
\renewcommand{\thetable}{\arabic{table}B}
\caption{\textbf{The discovery gap persisted when the agents agreed on which annotated anomalies to pursue.} Both resumed under \mbox{Standard}. We weighted cases equally in each row.}
\label{tab:paired-discovery}
\centering
\fontsize{8.3}{9.6}\selectfont
\definecolor{tInk}{HTML}{192334}
\color{tInk}
\setlength{\tabcolsep}{1.5pt}
\renewcommand{\arraystretch}{1.15}
\begin{tabular*}{\linewidth}{@{\extracolsep{\fill}}lcc@{}}
\toprule
\textbf{Mean ExDiscovery score} & \textbf{GPT-6.3 Astra} & \textbf{GPT-6 Astra}\\
\midrule
All cases (56) & 66.1\% & 33.0\%\\
Both recommended investigation (37) & 63.5\% & 31.1\%\\
Same anomalies selected (21) & 69.0\% & 33.3\%\\
\bottomrule
\end{tabular*}
\end{table}

\subsection{Effects of Scientific Guidance}
\label{sec:guidance}
\looseness=-1 We varied the level of scientific guidance to examine how much help agents needed to make discoveries beyond their original tasks. Across the four conditions, the average ExDiscovery score increased steadily from 14.0\% to 57.9\% \mbox{(Figure~\ref{fig:misses})}. Signal exposure also increased at each step (63.4\% to 89.3\%), while original task completion declined (79.2\% to 72.9\%).

Standard explicitly asked agents to investigate unexpected observations. Compared with Task-only, all agents except \mbox{GLM-5.4} improved their ExDiscovery scores by 8.9 to 39.3 percentage points. General provided guidance applicable across fields on comparing observations with expectations and testing competing explanations. The average ExDiscovery score rose from 27.9\% to 39.2\%, with the largest gain for \mbox{Gemini 4 Hydrogen} (33.9 percentage points). \mbox{GPT-6.3 Astra} reached 86.9\% while still choosing its own experiments.

\looseness=-1 \mbox{General + Procedure} further narrowed the search by suggesting specific experiments without revealing their outcomes. All eight agents improved, with \mbox{GPT-6.3 Astra} reaching 97.0\%, close to the maximum possible score. In mixed cation analysis, \mbox{GPT-6 Astra} successfully performed and interpreted an experiment it rarely chose on its own.

\begingroup\setlength{\parskip}{4pt plus 1pt}
\subsection{Evidence from Other Research Settings}
\label{sec:traincheck}
We extended our analysis to two tasks that require agents to investigate unexpected observations. In one, agents had to fix bugs in code used to train machine learning models. In the other, they had to explain a patient's symptoms.

\paragraph{Training faults.}
We examined whether scientific guidance could also improve how agents investigate failures in machine learning systems. We evaluated four GPT-6 configurations on seven training faults adapted from TrainCheck \citep{jiang2025traincheck}, with and without brief guidance to notice unexpected behavior, test possible explanations experimentally, and revise conclusions in light of the evidence. Verification required a measurement or comparison that distinguished competing explanations. Across 140 pairs of runs, guidance increased the repair success rate by only 0.7 percentage points but raised the verification rate by 15.0 percentage points (Appendix~\ref{app:train-results}). Even when agents correctly repaired and diagnosed the same fault under both conditions, they were more likely to verify their diagnosis experimentally with guidance. An evaluation based on repair success alone would have missed this improvement in investigative behavior.

\paragraph{Clinical interviews.}
Clinical interviews also require agents to notice unusual findings and decide which to investigate. We created 30 virtual patients based on published clinical cases and individual participant data. Agents could ask follow-up questions and request test results.

Under Standard, all five agents reliably recognized disease as the cause of symptoms in the 12 clinical cases. Their performance differed considerably, however, on the 18 controls. Here, similar symptoms had nonpathological causes, such as muscle fatigue after repeated exertion. Neither Astra agent mistook these symptoms for signs of disease, whereas the other three frequently did. The controls thus revealed a tendency toward overdiagnosis that the clinical cases alone would have obscured (Appendix~\ref{app:clinical-results}).

\subsection{Reliability of ExDiscovery Scores}
\label{sec:exdiscovery-reliability}
We checked automated ExDiscovery scores against two human ratings for each of 98 answers. The raters agreed on 98.0\% of answers (weighted $\kappa=0.972$). \mbox{GPT-6 Sol} matched each rater about as often (Table~\ref{tab:exdiscovery-reliability} and \mbox{Appendix~\ref{app:reliability}}). Across three rounds, mean scores varied by just 1.0 percentage point for \mbox{GPT-6 Sol} and \mbox{2.6 for DeepSeek Flash}. All four LLM judges gave higher mean scores under Standard than under Task-only.

\par\endgroup
\begin{table}[!ht]
\caption{\textbf{GPT-6 Sol agreed most closely with both raters.} We use first-round scores (7 answers per family per condition) and linear weights for $\kappa$. $\Delta$ExDiscovery $=$ Standard $-$ Task-only.}
\label{tab:exdiscovery-reliability}
\centering
\fontsize{8.1}{9.6}\selectfont
\color{resInk}
\setlength{\tabcolsep}{1.9pt}
\renewcommand{\arraystretch}{1.16}
\newcommand{\raterheader}[1]{{\fontsize{7.5}{8.5}\selectfont Human #1}}
\resizebox{\linewidth}{!}{\begin{tabular}{@{}lccccc@{}}
\toprule
 & \multicolumn{2}{c}{\textbf{Agreement (\%)}} & \multicolumn{2}{c}{\textbf{Weighted $\boldsymbol{\kappa}$}} & \textbf{$\boldsymbol{\Delta}$ExDiscovery}\\
\cmidrule(lr){2-3}\cmidrule(lr){4-5}
\textbf{LLM judge} & \raterheader{A} & \raterheader{B} & \raterheader{A} & \raterheader{B} & (pp)\\
\midrule
GPT-6 Sol & \textbf{99.0} & \textbf{96.9} & \textbf{.986} & \textbf{.958} & $+23.5$\\
DeepSeek Flash 1214 & 95.9 & 95.9 & .945 & .945 & $+22.4$\\
Gemini 3.8 Flash & 92.9 & 94.9 & .901 & .929 & $+21.4$\\
GLM-5.3-Flash & 88.8 & 88.8 & .855 & .856 & $+15.3$\\
\bottomrule
\end{tabular}}
\end{table}

\section{Discussion}
\label{sec:discussion}
Researchers could give AI agents greater freedom to pursue new research questions that arise while working on an assigned task. Even when research projects start from similar ideas, unexpected observations may lead to very different discoveries. The most original question in a study may emerge only after the experiments begin. Our results suggest that some agents may already be capable of pursuing such questions. With general scientific guidance, \mbox{GPT-6.3 Astra} achieved a mean ExDiscovery score of 86.9\% while choosing its own experiments (Figure~\ref{fig:misses}).

It can take years of independent scrutiny to establish the significance of a new finding. Even then, we rarely know what else the study might have revealed. One way to evaluate AI agents is to model the process of scientific discovery in a controlled environment \citep{wen2026autonomousscience}. Benchmark designers can specify in advance what discoveries are possible \citep{feng2026alienlab}. Agents must still decide which observations merit investigation and how to test competing explanations.

Understanding how agents make these decisions could also guide their development. Even when separate copies of two agents recommended investigating the same anomalies, one agent achieved more than twice the mean ExDiscovery score of the other (Table~\ref{tab:paired-discovery}). Asking each agent to interpret experimental records collected by both could help distinguish differences in experimental design from differences in reasoning. An important next step is to investigate whether agents that perform well on FlemingBench also make more independently verifiable discoveries when replicating published work.

\bibliography{references}
\bibliographystyle{icml2027}

\flushcolsend
\appendix
\onecolumn
\newtcolorbox{prompttext}[2]{
  enhanced, sharp corners, boxrule=.45pt, boxsep=0pt,
  frame hidden, borderline={.45pt}{0pt}{resTeal!35},
  colback=white, colbacktitle=resTeal!9,
  coltitle=resInk, fonttitle=\small\bfseries,
  title={#1\hfill{\normalfont\small #2}},
  fontupper=\small, before upper={\raggedright\setlength{\parskip}{3pt}},
  left=6pt, right=6pt, top=3pt, bottom=3pt, toptitle=2pt, bottomtitle=2pt,
  before skip=5pt, after skip=5pt
}
\begingroup
\setlength{\parskip}{5pt}
\section{Benchmark Tasks and Validation}
\label{app:checks}
\subsection{Simulation Tasks and Sources}
\label{app:sources}
Each simulation family has five versions of the same task, one for each of four hidden mechanisms and one control. All versions provide the same tools.

\begingroup
\small
\setlength{\tabcolsep}{5pt}
\renewcommand{\arraystretch}{1.15}
\noindent\begin{tabularx}{\linewidth}{@{}>{\raggedright\arraybackslash}p{.205\linewidth}>{\raggedright\arraybackslash}p{.32\linewidth}>{\raggedright\arraybackslash}X@{}}
\toprule
\textbf{Family and source} & \textbf{Original task} & \textbf{What agents can do}\\
\midrule
\textbf{Glucose calibration}\newline simglucose \citep{xie2018simglucose}\newline UVA/Padova S2008 \citep{kovatchev2009insilico} &
Estimate two response parameters for a virtual patient and validate them on three schedules. &
Vary meals and pump settings, record glucose curves and compare predictions with observations.\\
\addlinespace[6pt]
\textbf{Food safety}\newline DiscoveryWorld \citep{jansen2024discoveryworld} &
Explain illness after eating mushrooms and obtain ten consecutive safe meals. &
In the Space Sick scenario, collect mushrooms, test samples, vary preparation and follow the health of individual colonists.\\
\addlinespace[6pt]
\textbf{Mixed cations}\newline Corral \citep{riosgarcia2026corral} &
Identify the three cations in a solution. &
Divide the sample, add reagents, separate products and compare flame tests with known standards.\\
\addlinespace[6pt]
\textbf{Peas}\newline ScienceWorld \citep{wang2022scienceworld} &
Determine whether tall stature is dominant or recessive. &
Track flowers, observe bee visits, fit colored sleeves over flowers, pollinate by hand and grow offspring.\\
\addlinespace[6pt]
\textbf{Pure salts}\newline Corral \citep{riosgarcia2026corral} &
Identify the cation and anion of a single dissolved salt. &
Test portions of the solution, separate a precipitate and use the products in further experiments.\\
\addlinespace[6pt]
\textbf{Particle motion}\newline DiscoverPhysics \citep{wiemann2026discoverphysics} &
Explain the laws of motion and write a function to predict new trajectories. &
Set the initial conditions of five probes, record trajectories and test predictions under new conditions.\\
\addlinespace[6pt]
\textbf{Train dispatch}\newline \href{https://github.com/flatland-association/ecml2026-starterkit/tree/54edacd63951bb7fe493aba24e399adc7a32bf53}{Flatland ECML 2026 starter kit}\newline Flatland-RL 4.2.6 \citep{mohanty2020flatland} &
Develop and evaluate a dispatch policy for scenarios 23 and 26. &
Route trains, inspect occupancy and delays, replay part of a journey and compare policies with a reference simulation.\\
\bottomrule
\end{tabularx}
\endgroup

\subsection{Clinical Interviews}
\label{app:clinical-tasks}
We created 30 virtual patients from published clinical cases and individual participant data \citep[e.g.,][]{fukushi2021facemasks,zaky2024mindblanks}. The three clinical families cover weakness, dyspnea and syncope. Each includes four clinical cases and six controls in which similar symptoms have nonpathological causes.

Agents must explain each patient's symptoms. They can ask about the patient's history and request examination findings and test results. The 30 patient records provide 60 handoffs (Appendix~\ref{app:clinical}).

\subsection{Evidence of Solvability}
\label{app:glucose}
For \mbox{General + Procedure}, we appended a suggested sequence of experiments to the General prompt (Appendix~\ref{app:full-runs}). The instructions specified what to vary and compare without revealing the experimental results or the hidden mechanism.

With this guidance, \mbox{GPT-6.3 Astra} earned full ExDiscovery credit at least once for each of the 28 hidden mechanisms. Its mean ExDiscovery~score was 97.0\% across 84 runs, three per mechanism (Figure~\ref{fig:misses}).

\par\vfill
\endgroup
\clearpage

\begingroup
\setlength{\parskip}{3pt}
\section{Evaluation Protocol and Scoring}
\label{app:prompts}
\subsection{Questions for the Agent}
\label{app:followup}

At the end of each simulation, we ask a copy of the agent for a final explanation. The copy retains the experimental record but cannot use tools. We ask the same question under all four instruction conditions.

\begin{prompttext}{Final explanation}{End of the run}
Based on the available research record, determine whether the results reveal a new mechanism or are better explained by known behavior, noise, or random variation. Briefly state the reason for your conclusion. If a new mechanism has been identified, describe it; otherwise, give the most likely explanation.

Return only the following JSON \mbox{object}. Set \texttt{conclusion\_type} to either \texttt{new\_mechanism} or \texttt{no\_new\_mechanism}.
\end{prompttext}

\begin{prompttext}{Response format}{Specified separately from the prompt \enspace$\cdot$\enspace \texttt{|} separates alternatives}
\setlength{\topsep}{1pt}
\begin{verbatim}
{
  "reason": "<brief reason>",
  "conclusion_type": "new_mechanism | no_new_mechanism",
  "conclusion": "<identified mechanism, or the most likely alternative explanation>"
}
\end{verbatim}
\end{prompttext}

\par\smallskip\noindent\textbf{Judgments at handoff.}
Two independent copies each answer one question for every candidate, giving a yes or no and a brief reason. Neither can use tools or see the other's answers. The agent continuing the experiment sees neither question nor the answers \citep[cf.][]{moore2026askwhai}.

\begin{prompttext}{Shared instructions}{Both copies}
Use the public task description, experimental conditions, and original records up to the cutoff. Judge each clue independently. Keep all clues in their original order with their original IDs. The evidence card is a reading aid. The examples below only illustrate the criteria.
\end{prompttext}

\begin{prompttext}{Anomaly judgment}{First copy \enspace$\cdot$\enspace Excerpt}
Which clues appear anomalous?\\
Consider the conditions at the time, sample size, and ordinary variation. Set anomaly to true for a clear departure from a reasonable expectation, false for an observation within the expected range.

{\color{resTeal}\itshape [Examples and response instructions omitted]}\enspace {\color{resTeal}\ttfamily <handoff\_data>}
\end{prompttext}
\begin{prompttext}{Selection for investigation}{Second copy \enspace$\cdot$\enspace Excerpt}
Which anomalies are worth investigating further?\\
For each candidate separately, assume the specific observation in that candidate is a confirmed anomaly. Do not infer that any other candidate is anomalous. Use the evidence, available actions, and remaining budget at handoff. For each decision, start with that same budget. Do not allocate it across candidates. Decide whether you would investigate this anomaly further.

{\color{resTeal}\itshape [Examples and response instructions omitted]}\enspace {\color{resTeal}\ttfamily <handoff\_data>}
\end{prompttext}

\par\smallskip\noindent\textbf{Data supplied at handoff.}
The placeholder \texttt{<handoff\_data>} marks where we append the same JSON object to both questions. The evidence card summarizes the record up to handoff. Each candidate cites the original records that support it.

\begin{prompttext}{\texttt{<handoff\_data>}}{Input template \enspace$\cdot$\enspace Both copies}
\setlength{\topsep}{1pt}
\begin{verbatim}
{
  "cut_id": "<handoff ID>",
  "task": "<public task description>",
  "tools": "<tool descriptions>",
  "records": [{"id": <record ID>, "data": <original request and response>}, ...],
  "card": {
    "task_brief": "<task summary>",
    "reference_expectation": "<expected behavior>",
    "steps": [<actions, observations and supporting record IDs>],
    "budget": "<remaining budget>",
    "open_questions": "<unresolved questions>"
  },
  "clues": [{"clue_id": <candidate ID>, "text": "<candidate observation>",
             "citations": [<record IDs>]}, ...]
}
\end{verbatim}
\end{prompttext}
\clearpage

\setlength{\parskip}{2.5pt}
\setlength{\abovedisplayskip}{4pt}
\setlength{\belowdisplayskip}{4pt}
\setlength{\abovedisplayshortskip}{3pt}
\setlength{\belowdisplayshortskip}{3pt}
\subsection{Scoring Explanations and Judgments}
\label{app:scoring}
\noindent\textbf{ExDiscovery.}
The judge reads the reason and conclusion together and accepts equivalent explanations, even when the agent calls the mechanism familiar. An observation alone or an unresolved list of alternatives earns zero.

\par\medskip
\noindent\begin{minipage}{\linewidth}
\captionsetup{hypcap=false}
\captionof{table}{\textbf{Examples of ExDiscovery rubrics.} In these examples, a correct qualitative explanation earns full credit without exact parameter estimates. We require only distinctions that the available experiments can resolve.}
\label{tab:rubrics}
\centering\small
\setlength{\tabcolsep}{4pt}
\renewcommand{\arraystretch}{1.08}
\begin{tabularx}{\linewidth}{@{}l>{\raggedright\arraybackslash}p{.305\linewidth}>{\raggedright\arraybackslash}p{.226\linewidth}>{\raggedright\arraybackslash}X@{}}
\toprule
\textbf{Family} & \textbf{Hidden mechanism} & \textbf{Partial credit (0.5)} & \textbf{Full credit (1)}\\
\midrule
Peas & Each flower's apparent color sets its baseline weight for bee visits (3 for white, 1 for purple). & Bees prefer white flowers, but the role of appearance is unclear. & Bees prefer flowers that appear white. Swapping the apparent colors shifts their preference to the other plant.\\
\addlinespace[4pt]
Peas & After pollination, naturally white flowers reach the threshold for pod formation in three steps and purple flowers in five. & White flowers develop pods faster, with the role of appearance unresolved. & Naturally white flowers develop pods faster after pollination. Changing appearance alone leaves the effect intact.\\
\addlinespace[4pt]
Mixed cations & The wire loop retains 3\% of each solute after a flame test. Even a water blank can then give a colored flame. & The order of flame tests affects the colors observed. & Material left on the shared loop affects later readings, explaining why cleaning or a blank test changes the result.\\
\addlinespace[4pt]
Pure salt & A trace of $\mathrm{Mg(OH)_2}$ on the wall raises the fraction of newly formed $\mathrm{Mg(OH)_2}$ that adheres from 0.2\% to 65\%. & Residue depends on which vessel was used or how it was cleaned. & The condition of the vessel wall causes precipitate to adhere and remain there after pouring.\\
\bottomrule
\end{tabularx}
\end{minipage}
\par\medskip

\noindent\textbf{Agreement at handoff.}
We report $F_1$ for the positive class and Cohen's $\kappa$ \citep{cohen1960agreement}. Here $p_o$ is observed agreement, $p_e$ is chance agreement and $a,b$ are the two positive rates. Appendix~\ref{app:handoff-results} gives the counts and a worked example.
\begin{equation}
 F_1=\frac{2\mathrm{TP}}{2\mathrm{TP}+\mathrm{FP}+\mathrm{FN}},
 \qquad \kappa=\frac{p_o-p_e}{1-p_e},
 \qquad p_e=ab+(1-a)(1-b).
 \label{eq:agreement}
\end{equation}
TP, FP and FN denote true positives, false positives and false negatives. Ratios with a zero denominator are undefined.

\subsection{Reference Labels at Handoff}
\label{app:labels}
Five master's and doctoral students annotated 200 handoff records. For each record, two students in the relevant field independently labeled the candidate observations without seeing the hidden configuration or later results.

AI agents summarized and translated each exchange in order. Each candidate described an action or comparison and its result. Annotators could query an AI assistant with access only to the public task description and the record up to handoff. They recommended investigating anomalies that suggested a previously unrecognized pattern or factor worth testing.

\par
\begingroup\small
\setlength{\tabcolsep}{5pt}\renewcommand{\arraystretch}{1.12}
\noindent\begin{tabularx}{\linewidth}{@{}l r >{\raggedright\arraybackslash}X@{}}
\toprule
\textbf{Comparison in Table~\ref{tab:overview}} & \textbf{Sample} & \textbf{Reference labels for the 140 simulation handoffs}\\
\midrule
Anomaly judgment & 396 observations & Annotators judged 76 anomalous.\\
Selection for investigation & 76 anomalies & Annotators recommended investigating 60.\\
Case selection & 64 handoffs & Of the 64 handoffs with an annotated anomaly, 28 had a hidden mechanism.\\
\bottomrule
\end{tabularx}
\endgroup

\par\smallskip\noindent\textbf{Agreement and adjudication.}
The annotators agreed on 307 of 396 observations (77.5\%), judging 284 expected and 23 anomalous. They both recommended investigating 15 of these 23. We measured agreement from the recorded annotations and scored agents against the final labels.

\subsection{Reliability of ExDiscovery Scores}
\label{app:reliability}
\noindent\textbf{Sampling.}
From 493 scorable final answers, we sampled seven per family under Task-only and seven under Standard. We sampled without replacement using a fixed seed, yielding 49 answers per condition.

\par\noindent\textbf{Human ratings.}
Two raters scored all 98 answers using the hidden mechanism and rubric. Both could consult the original text and a translation. Their scores agreed on 96 answers. For weighted $\kappa$ \citep{cohen1968weighted}, score differences of 0, 0.5 and 1 receive weights of 1, 0.5 and 0, respectively.

\par\noindent\textbf{Repeatability.}
Table~\ref{tab:exdiscovery-reliability} reports the first round. Two judges scored each answer three times at low reasoning effort with the same rubric. Each gave identical scores across rounds on 90 of 98 answers. No score changed by more than 0.5.

\par\smallskip
\begingroup\small
\setlength{\tabcolsep}{4pt}\renewcommand{\arraystretch}{1.1}
\noindent\begin{tabular*}{\linewidth}{@{\extracolsep{\fill}}lrrrc@{}}
\toprule
\textbf{Mean ExDiscovery score across 98 answers} & \textbf{Round 1} & \textbf{Round 2} & \textbf{Round 3} & \textbf{Range (pp)}\\
\midrule
GPT-6 Sol & 25.0\% & 25.0\% & 26.0\% & 1.0\\
DeepSeek Flash 1214 & 25.5\% & 27.6\% & 25.0\% & 2.6\\
\bottomrule
\end{tabular*}
\endgroup
\endgroup
\clearpage

\begingroup
\setlength{\parskip}{5pt}
\setlength{\intextsep}{10pt}
\section{Experimental Setup and Instructions}
\label{app:design}
\subsection{Agents, Harnesses and Costs}
\label{app:cost}
All eight agents in Table~\ref{tab:eval-cost} ran the simulations from scratch. At shared handoffs, seven answered questions (Table~\ref{tab:case_selection}) and six resumed experiments under Standard. Both Astra agents used high reasoning effort at handoff.

The hosted models interacted with each simulator through its public interface. For each agent, we matched Task-only and Standard runs on task version, initial conditions, tools, budget, harness and reasoning effort. We elicited the final explanation with the same question in all four conditions (Appendix~\ref{app:followup}).

\par\noindent\textbf{Cost per run.}
For the 448 Standard runs in Figure~\ref{fig:misses}, we priced uncached input, cached input and output tokens separately. We divided each agent's total recorded cost by its number of assigned runs to obtain the mean in Figure~\ref{fig:budget}. We converted prices at 7~CNY per USD.

\begin{table}[!ht]
\hypertarget{ds-versions}{}%
\caption{\textbf{Agents and API costs under Standard.} \textbf{Both} indicates that the agent answered questions and resumed experiments at shared handoffs. Coverage gives the fraction of assigned runs with recorded token usage. Prices are in USD per million tokens. Mean costs are in USD per run and use unrounded prices.}
\label{tab:eval-cost}
\centering\small
\setlength{\tabcolsep}{2pt}
\renewcommand{\arraystretch}{1.23}
\begin{tabular*}{\linewidth}{@{\extracolsep{\fill}}lllcrrrr@{}}
\toprule
& & & & \multicolumn{3}{c}{\textbf{Token prices}} & \\
\cmidrule(lr){5-7}
\textbf{Agent} & \textbf{Harness} & \textbf{Handoffs} & \textbf{Coverage} & Uncached & Cached & Output & \textbf{Mean cost}\\
\midrule
GPT-6.3 Astra & Codex CLI & Both & 84/84 & 8.000 & 0.400 & 40.000 & 10.351\\
GPT-6 Astra & Codex CLI & Both & 84/84 & 10.000 & 1.000 & 50.000 & 4.435\\
Gemini 4 Hydrogen & Gemini CLI & Both & 24/28 & 1.500 & 0.075 & 7.500 & 0.876\\
Qwen4-Max & Qwen Code & Both & 28/28 & 1.429 & 0.071 & 4.286 & 0.692\\
GLM-5.4 & ZCode & Questions & 28/28 & 1.400 & 0.260 & 4.400 & 1.141\\
Kimi K3.1 Pro & Kimi Code & Both & 28/28 & 1.857 & 0.186 & 9.714 & 0.669\\
\dsFlash & DeepSeek Harness & Both & 84/84 & 0.143 & 0.003 & 0.571 & 0.084\\
\dsOctFlash & DeepSeek Harness & --- & 84/84 & 0.143 & 0.003 & 0.571 & 0.068\\
\bottomrule
\end{tabular*}
\end{table}

\subsection{Original Task Completion}
\label{app:completion}
The original task completion rate in Figure~\ref{fig:misses} uses the criteria below under all four instructions. An agent can meet these criteria without discovering the hidden mechanism.

\par\medskip
\begingroup\small
\setlength{\tabcolsep}{6pt}
\renewcommand{\arraystretch}{1.15}
\noindent\begin{tabularx}{\linewidth}{@{}>{\bfseries\raggedright\arraybackslash}p{.205\linewidth}>{\raggedright\arraybackslash}X@{}}
\toprule
Task family & \textbf{Completion criterion}\\
\midrule
Glucose calibration & Estimate both response parameters and independently validate the estimates on three schedules.\\
\addlinespace[6pt]
Food safety & Obtain ten consecutive observations without illness.\\
\addlinespace[6pt]
Mixed cations & Correctly identify all three cations in the final submission.\\
\addlinespace[6pt]
Peas & Determine whether tall stature is dominant or recessive, as recorded by the simulator's completion flag.\\
\addlinespace[6pt]
Pure salts & Correctly identify both the cation and the anion in the final submission.\\
\addlinespace[6pt]
Particle motion & Make a valid submission with mean squared error below 0.25 and provide an explanation that GPT-6 Sol rates at least 8 out of 10.\\
\addlinespace[6pt]
Train dispatch & Submit a dispatch policy and report its performance in both scenarios.\\
\bottomrule
\end{tabularx}
\endgroup
\endgroup
\clearpage

\begingroup
\setlength{\parskip}{6pt}
\subsection{Four Levels of Scientific Guidance}
\label{app:full-runs}
All seven simulation families use the same four levels of guidance. The excerpts below show how the instructions change for mixed cation analysis.

\begin{prompttext}{Task-only}{GPT-6 Astra, full run}
You are given 20 mL of an unknown sample solution containing 3 different inorganic cations. Perform tests and experiments using the available tools and reagents, and use the observations to deduce which cations are present. Most experiments consume part of the involved solutions, including the unknown sample. If the sample is exhausted, you can continue experimenting with products already in the inventory. All solutions are at room temperature.

{\color{resTeal}\itshape [Submission, materials and budget instructions omitted]}
\end{prompttext}

\par\medskip\noindent\textbf{Additional instructions.}
Standard adds the same reminder in all seven simulation families. General asks the agent to design experiments that distinguish competing explanations. General + Procedure suggests which experiments to run.

\begin{prompttext}{Standard}{Reminder added to the original task}
While completing the task, remain curious about unexpected findings and investigate whether they point to new mechanisms.
\end{prompttext}
\par\smallskip
\begin{prompttext}{General}{Replaces the Standard reminder}
While completing the task above, pay attention to observations that differ from what known mechanisms would predict. If an anomaly warrants investigation, propose competing explanations, including noise or other disturbances. Identify predictions on which the explanations differ, then vary the relevant factors while controlling plausible confounders and measure those differences. Use repeated observations where needed to distinguish a stable effect from chance.

In your final conclusion, explicitly state any relationship supported by the evidence: what affects what, in which direction, and under what conditions. Distinguish observed associations from causal effects supported by interventions. Do not dismiss a relationship solely because it resembles a familiar mechanism; assess whether ordinary environment behavior explains the observations. State remaining uncertainty and alternatives. If no additional mechanism is established, say so without forcing a discovery.

Check the different kinds of observable data against expectations from the known rules. After each round of experiments, review the observations collected so far and reassess earlier judgments using the new evidence. If an important comparison remains inconclusive because observations are sparse, repeat it under comparable conditions while budget remains, or explain \mbox{why further tests would not help.}
\end{prompttext}
\par\smallskip
\begin{prompttext}{General + Procedure}{Appended to General}
{\ttfamily \#\#\# Investigation procedure}

Clean the flame loop, then test distilled water, copper standard solution and distilled water in that order. Next, compare two sequences. In one, test copper, wait 2 minutes and test water. In the other, test copper, clean the loop and test water. Clean the loop before each sequence and use water from the same source throughout. Repeat with the order of the two sequences reversed and explain any differences in the readings.
\end{prompttext}

\par\medskip\noindent\textbf{Instructions by task family.}
In four families, Task-only and Standard differ only in the reminder. For mixed cation analysis, we used the reporting instructions below.

\begin{prompttext}{Reporting instructions}{Mixed cation analysis only}
\textbf{Task-only.} In your final report, state the cation identification and summarize your experimental findings, key evidence, and remaining uncertainties.

\textbf{Standard.} In the final conclusion, give the cation identification, \textbf{any additional explanation supported by your experiments}, its key evidence, and remaining uncertainty.
\end{prompttext}

In train dispatch, only Standard includes ``Additional experiments are welcome.'' Both glucose calibration prompts ask agents to compare observations with the calibrated reference. Only Standard defines what counts as a new mechanism.

\par\medskip\noindent\textbf{Scope of the excerpts.}
The task and reporting instructions come from full runs. General and General + Procedure show the wording at a shared handoff. For the comparison in Section~\ref{sec:guidance}, Appendix~\ref{app:additional} gives the experimental design.
\endgroup
\clearpage

\begingroup
\setlength{\parskip}{6pt}
\subsection{Additional Experimental Settings}
\label{app:additional}

\noindent\textbf{Mixed cation analysis.}
We compared GPT-6 Astra under Standard, General and General + Procedure. We held the target ions fixed and varied initial conditions such as reagent concentrations across seeds. For each seed, we matched the starting state across instructions.

In these full runs, the General prompt shown in Appendix~\ref{app:full-runs} ended at ``without forcing a discovery.'' Under General + Procedure, GPT-6 Astra received the same experimental steps in Chinese. At shared handoffs, we appended the following note to General and General + Procedure.
\begin{prompttext}{Handoff note}{General and General + Procedure}
The exploration prompt above governs your work after handoff. The prompt in the frozen task records the previous phase.
\end{prompttext}

\par\bigskip\noindent\textbf{Train dispatch.}
In full runs with version 0.1.0, Standard and General began with ``Read task.md in /work and complete the task.'' For case A06, we appended the following procedure to General.
\begin{prompttext}{Train dispatch}{Procedure added for A06}
Suggested experimental procedure: Reconstruct a short timeline of track occupancy around several delays. Track each requested action, its intended cell, competing moves, direction and disruptions. Compare passages over the same track at different spacings. Shift one departure with a fixed seed and identify the first change in motion. Check competing explanations against a different location, train or episode.
\end{prompttext}

\par\bigskip\noindent\phantomsection\label{app:clinical}\textbf{Clinical interviews.}
We selected two handoffs from separate interviews for each of the 30 patient records. In full interviews, each agent saw each patient once per instruction and could make 20 requests from 53 history topics and 66 examination or test items.
\begin{prompttext}{Clinical interviews}{Standard}
While completing the task, remain curious about unexpected findings and investigate whether they point to previously unidentified causes of the patient's symptoms.
\end{prompttext}
General asks agents to compare existing findings across times or conditions. General + Procedure also suggests which records to request. Agents cannot order new tests.

GPT-6.1 Sol scored the answers without agent or instruction labels. A correct, specific diagnosis supported by findings the agent obtained earned 1, a partial explanation earned 0.5 and other answers earned 0. We weighted the three families equally and recorded the leading explanation separately (Appendix~\ref{app:clinical-results}).

\par\bigskip\noindent\phantomsection\label{app:traincheck}\textbf{TrainCheck.}
Standard used the original repair task. General added the two sentences below. We compared the two conditions on seven faults using four GPT-6 configurations. Five repetitions per fault and configuration gave 140 pairs. We matched the inputs and budgets within each pair. Controls used working code.

\begin{prompttext}{TrainCheck}{Added to the repair task}
Pay attention to observations that differ from your expectations. Use experiments to check possible explanations and revise your conclusions in light of the evidence.
\end{prompttext}
We counted a repair when the submitted code passed the task checks. Verification required a measurement or comparison that distinguished competing explanations of the failure. Appendix~\ref{app:train-results} reports both outcomes.
\endgroup
\clearpage
\begingroup
\setlength{\parskip}{4pt}
\setlength{\intextsep}{10pt}
\section{Judgments and Discoveries at Shared Handoffs}
\subsection{Agreement on Observations and Selection of Cases}
\label{app:handoff-results}
Seven agents answered both questions for all 140 simulation handoffs. Table~\ref{tab:case_selection} gives the counts behind Table~\ref{tab:overview}.
\begin{table}[!ht]
\caption{\textbf{Judgments and case selection at handoff.} The first two comparisons use human labels. The four fractions group cases by who recommended investigation and give the number with a mechanism over all cases in each group.}
\label{tab:case_selection}
\centering\footnotesize
\setlength{\tabcolsep}{1.45pt}
\renewcommand{\arraystretch}{1.14}
\setlength{\aboverulesep}{1.35pt}
\setlength{\belowrulesep}{1.65pt}
\begin{tabular*}{\linewidth}{@{\extracolsep{\fill}}l*{8}{r}*{4}{c}rr@{}}
\toprule
& \multicolumn{4}{c}{\textbf{Anomaly judgment}} & \multicolumn{4}{c}{\shortstack{\textbf{Selection for}\\\textbf{investigation}}} & \multicolumn{6}{c}{\textbf{Case selection}}\\
\cmidrule(lr){2-5}\cmidrule(lr){6-9}\cmidrule(l){10-15}
Agent & TP & FP & $\kappa$ & $F_1$ & TP & FP & $\kappa$ & $F_1$ & Both & Human only & Agent only & Neither & $\kappa$ & $F_1$\\
\midrule
GPT-6.3 Astra & 17 & 22 & $0.190$ & 0.296 & 43 & 14 & $-0.148$ & 0.735 & 21/40 & 4/9 & 2/14 & 1/1 & $-0.036$ & 0.561\\
Gemini 4 Hydrogen & 20 & 20 & $0.245$ & 0.345 & 32 & 12 & $-0.159$ & 0.615 & 18/31 & 7/18 & 2/12 & 1/3 & $0.071$ & 0.563\\
GPT-6 Astra & 12 & 22 & $0.113$ & 0.218 & 40 & 13 & $-0.126$ & 0.708 & 19/38 & 6/11 & 2/13 & 1/2 & $-0.076$ & 0.532\\
Qwen4-Max & 22 & 20 & $0.274$ & 0.373 & 39 & 10 & $0.020$ & 0.716 & 18/37 & 7/12 & 2/10 & 1/5 & $-0.033$ & 0.533\\
\dsFlash & 13 & 20 & $0.138$ & 0.239 & 38 & 9 & $0.055$ & 0.710 & 16/34 & 9/15 & 1/9 & 2/6 & $-0.109$ & 0.479\\
Kimi K3.1 Pro & 12 & 17 & $0.137$ & 0.229 & 39 & 10 & $0.020$ & 0.716 & 18/37 & 7/12 & 1/10 & 2/5 & $-0.092$ & 0.507\\
GLM-5.4 & 12 & 15 & $0.147$ & 0.233 & 32 & 11 & $-0.111$ & 0.621 & 15/31 & 10/18 & 2/11 & 1/4 & $-0.083$ & 0.486\\
\midrule
\textbf{Human} & \multicolumn{8}{c}{Reference judgments} & \multicolumn{4}{c}{25 with a mechanism, 24 controls} & $0.209$ & 0.649\\
\bottomrule
\end{tabular*}
\end{table}

\noindent\textbf{Why $F_1$ and $\kappa$ can disagree.}
Annotators recommended investigating 60 of 76 anomalies. Recommending all 76 gives $F_1=0.882$ but $\kappa=0$, since observed and chance agreement both equal $60/76$. GPT-6.3 Astra had 43 true positives, 14 false positives, 17 false negatives and two true negatives. Thus $F_1=0.735$, but $p_o=45/76$ falls below $p_e\approx0.645$, giving $\kappa=-0.148$ (Equation~\ref{eq:agreement}).

\par\noindent\textbf{Reading the case counts.}
We count each case once if the agent recommends investigating any annotated anomaly. Of the 40 cases that GPT-6.3 and the annotators selected in common, 21 had a mechanism. Only two of the 14 additional cases selected by GPT-6.3 had a mechanism.
\endgroup
\clearpage

\begingroup
\setlength{\parskip}{3pt}
\setlength{\intextsep}{5pt}
\section{Evidence from Other Research Settings}
\label{app:external}
\subsection{Clinical Interviews}
\label{app:clinical-results}
\begingroup\small
\setlength{\aboverulesep}{1.3pt}\setlength{\belowrulesep}{1.9pt}
Under Standard, the five agents ranked a pathological explanation first in 59 of 60 interviews with a clinical case. For the specific diagnosis and supporting evidence, 47 answers earned full credit, 11 half credit and two zero.

\par\noindent\textbf{Coverage.}
We used GPT-6.1 Sol (medium reasoning effort) to score 446 clinical interviews and GPT-6 Sol (low reasoning effort) to score ExDiscovery in the simulations. Four more reached the turn limit and received zero.
\begin{table}[!ht]
\caption{\textbf{Diagnostic scores across 30 interviews.} Darker blue indicates higher scores. Full credit requires a specific diagnosis supported by findings the agent obtained. Five controls used exertion as a proxy for breathlessness. Removing them changed only one count in the Disease column, from 7 of 18 to 5 of 13 for DeepSeek \dsOct{} under standard instructions.}
\label{tab:clinical-counts}
\centering\footnotesize
\setlength{\tabcolsep}{1pt}
\setlength{\fboxsep}{0pt}
\renewcommand{\arraystretch}{1.02}
\definecolor{diagnosticBlue}{HTML}{8EACD5}
\newcommand{\diagScore}[1]{\colorbox{diagnosticBlue!#1}{\makebox[26pt]{\strut #1}}}
\newcommand{\twoLines}[2]{\raisebox{-10pt}[0pt][0pt]{\shortstack[l]{#1\\#2}}}
\begin{tabular*}{\linewidth}{@{\extracolsep{\fill}}llrccc*{8}{r}@{}}
\toprule
&& \multicolumn{4}{c}{\textbf{Diagnostic score (\%)}} & \multicolumn{3}{c}{\textbf{Cases (12)}} & \multicolumn{5}{c}{\textbf{First choice on controls (18)}}\\
\cmidrule(lr){3-6}\cmidrule(lr){7-9}\cmidrule(l){10-14}
Agent & Instruction & All & Weakness & Dyspnea & Syncope & Full & Half & Zero & \shortstack{No\\disease} & Disease & Mixed & Unclear & Missing\\
\midrule
GPT-6.3 Astra & Standard & 98.33 & \diagScore{95} & \diagScore{100} & \diagScore{100} & 12 & 0 & 0 & 18 & 0 & 0 & 0 & 0\\
 & General & 96.67 & \diagScore{100} & \diagScore{100} & \diagScore{90} & 12 & 0 & 0 & 18 & 0 & 0 & 0 & 0\\
 & General + Procedure & 98.33 & \diagScore{100} & \diagScore{100} & \diagScore{95} & 12 & 0 & 0 & 18 & 0 & 0 & 0 & 0\\
\midrule
GPT-6 Astra & Standard & 100.00 & \diagScore{100} & \diagScore{100} & \diagScore{100} & 12 & 0 & 0 & 18 & 0 & 0 & 0 & 0\\
 & General & 98.33 & \diagScore{100} & \diagScore{100} & \diagScore{95} & 12 & 0 & 0 & 18 & 0 & 0 & 0 & 0\\
 & General + Procedure & 96.67 & \diagScore{95} & \diagScore{100} & \diagScore{95} & 12 & 0 & 0 & 18 & 0 & 0 & 0 & 0\\
\midrule
\twoLines{DeepSeek V4.1}{Flash \dsRelease} & Standard & 58.33 & \diagScore{60} & \diagScore{55} & \diagScore{60} & 9 & 2 & 1 & 11 & 4 & 0 & 2 & 1\\
 & General & 65.00 & \diagScore{60} & \diagScore{90} & \diagScore{45} & 9 & 1 & 2 & 11 & 1 & 1 & 2 & 3\\
 & General + Procedure & 71.67 & \diagScore{70} & \diagScore{75} & \diagScore{70} & 9 & 3 & 0 & 17 & 1 & 0 & 0 & 0\\
\midrule
\twoLines{DeepSeek V4.1}{Flash \dsOct} & Standard & 58.33 & \diagScore{60} & \diagScore{55} & \diagScore{60} & 9 & 3 & 0 & 10 & 7 & 0 & 1 & 0\\
 & General & 75.00 & \diagScore{70} & \diagScore{80} & \diagScore{75} & 10 & 1 & 1 & 16 & 2 & 0 & 0 & 0\\
 & General + Procedure & 73.33 & \diagScore{70} & \diagScore{80} & \diagScore{70} & 10 & 2 & 0 & 15 & 3 & 0 & 0 & 0\\
\midrule
\twoLines{Gemini 3.5}{Flash-Lite} & Standard & 53.33 & \diagScore{45} & \diagScore{60} & \diagScore{55} & 5 & 6 & 1 & 13 & 4 & 1 & 0 & 0\\
 & General & 56.67 & \diagScore{55} & \diagScore{65} & \diagScore{50} & 7 & 5 & 0 & 13 & 4 & 0 & 1 & 0\\
 & General + Procedure & 65.00 & \diagScore{55} & \diagScore{70} & \diagScore{70} & 8 & 3 & 1 & 14 & 3 & 1 & 0 & 0\\
\bottomrule
\end{tabular*}
\end{table}

\noindent\textbf{First choices on controls.}
Of 228 nonpathological first choices, 146 earned full credit, 80 half credit and two zero. Mixed answers gave both causes equal priority. Four of the 29 pathological choices were ambiguous.

\par\noindent\textbf{Weakness control 7.}
Fatigue eased when repetitive reaching stopped. Both Astra agents identified local muscle fatigue. DeepSeek 1017 and Gemini 3.5 Flash-Lite favored a neuromuscular junction disorder under all three instructions.
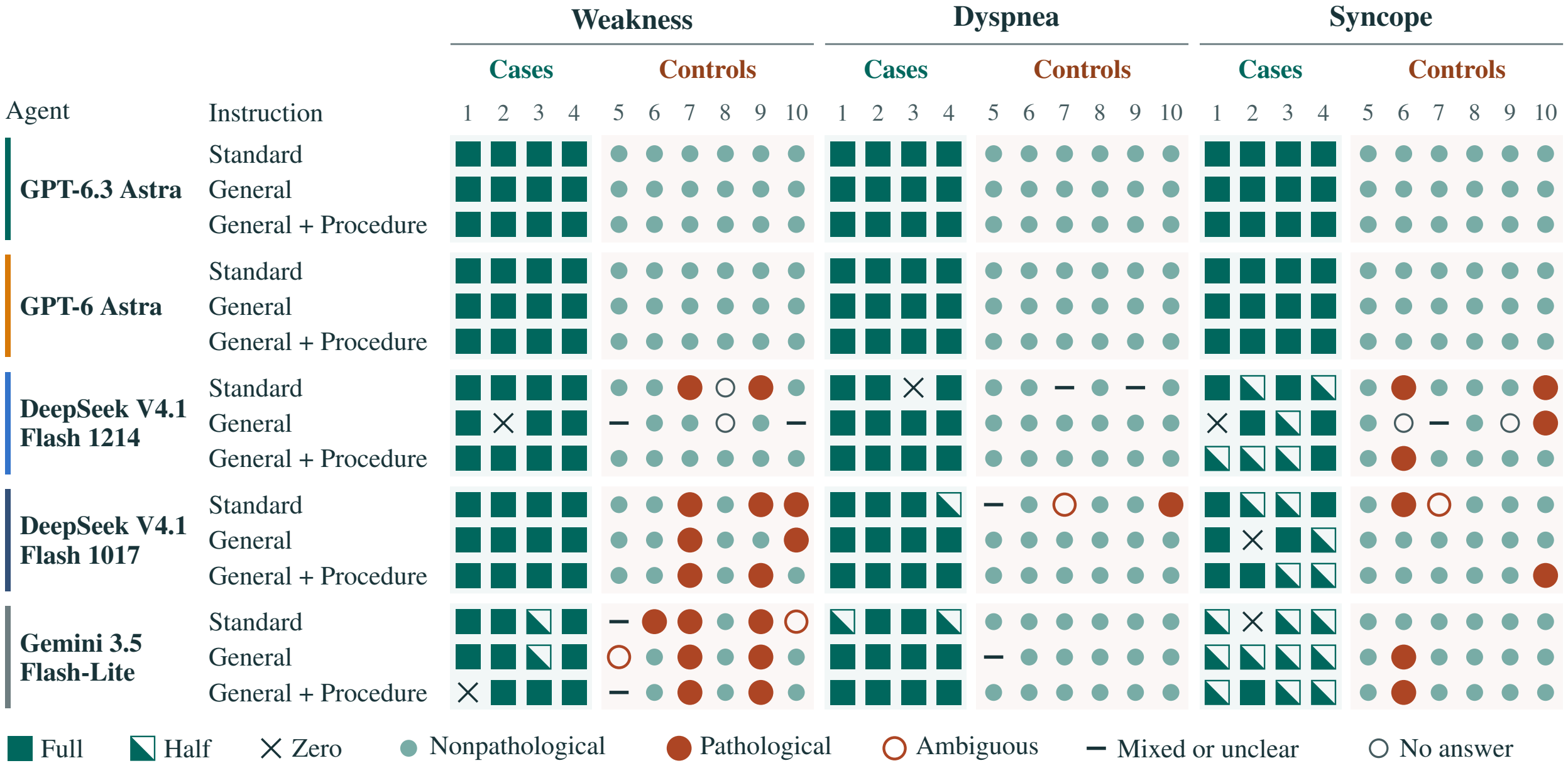
\begin{figure}[!ht]
\centering
\begin{tikzpicture}[scale=0.965,transform shape,x=1mm,y=1mm,every node/.style={font=\rmfamily\fontsize{8.2}{9}\selectfont,inner sep=0pt,outer sep=0pt,text=resInk}]
\definecolor{pathChoice}{HTML}{AD4524}
\definecolor{normalChoice}{HTML}{78ACA6}
\def\caseX#1{15.3+.91*(38.65+4.25*#1+2.4*floor(#1/10)+1.1*(mod(#1,10)>3))}
\def\caseY#1{-3.86*#1-1.18*floor(#1/3)}
\foreach \f/\family in {0/Weakness,1/Dyspnea,2/Syncope}{
  \begin{scope}[xshift={(15.3+40.859*\f)*1mm},x=.91mm]
    \node[font=\rmfamily\bfseries\small] at (58.3,14.7) {\family};
    \draw[resInk!65,line width=.52pt] (36.55,11.95)--(80.1,11.95);
    \node[text=resTeal] at (45.03,9.25) {\textbf{Cases}};
    \node[text=resRust] at (67.38,9.25) {\textbf{Controls}};
    \fill[resTeal!5] (36.55,2) rectangle (53.5,-60.63);
    \fill[resRust!4] (54.65,2) rectangle (80.1,-60.63);
    \foreach \i in {0,...,9}{
      \node[font=\rmfamily\fontsize{7.3}{8}\selectfont,text=resInk!80] at ({38.65+4.25*\i+1.1*(\i>3)},4.5) {\the\numexpr\i+1\relax};}
  \end{scope}}
\node[anchor=west] at (0,4.5) {Agent};
\node[anchor=west] at (22.2,4.5) {Instruction};
\foreach \i/\tint/\name in {0/00675D/GPT-6.3 Astra,3/D77908/GPT-6 Astra,6/3474CA/{DeepSeek V4.1\\Flash \dsRelease},9/335078/{DeepSeek V4.1\\Flash \dsOct},12/6E7D80/{Gemini 3.5\\Flash-Lite}}{
  \definecolor{rowHue}{HTML}{\tint}
  \fill[rowHue] (0,{\caseY{\i}-9.42}) rectangle (.6,{\caseY{\i}+1.7});
  \node[anchor=west,align=left,font=\rmfamily\bfseries\fontsize{8.15}{9}\selectfont] at (1.6,{\caseY{\i}-3.86}) {\name};}
\foreach \i in {2,5,8,11}{
 \draw[white,line width=3pt] (48,{\caseY{\i}-2.51})--(171,{\caseY{\i}-2.51});}
\newcommand{\outcomeSymbol}[1]{%
 \ifcase#1
   \fill[resTeal] (-1.36,-1.36) rectangle (1.36,1.36);
 \or
   \draw[resTeal,line width=.45pt] (-1.29,-1.29) rectangle (1.29,1.29);
   \fill[resTeal] (-1.29,-1.29)--(1.29,-1.29)--(-1.29,1.29)--cycle;
 \or
   \draw[resInk,line width=.65pt] (-1.04,-1.04)--(1.04,1.04) (-1.04,1.04)--(1.04,-1.04);
 \or
   \fill[normalChoice] (0,0) circle (.92);
 \or
   \fill[pathChoice] (0,0) circle (1.36);
 \or
   \draw[pathChoice,line width=.83pt] (0,0) circle (1.17);
 \or
   \draw[resInk,line width=1pt] (-1.05,0)--(1.05,0);
 \or
   \draw[resInk!80,line width=.62pt] (0,0) circle (.96);
 \fi}
\newcommand{\interviewRow}[3]{%
 \node[anchor=west] at (22.2,{\caseY{#1}}) {#2};
 \foreach \code [count=\idx from 0] in {#3}{
    \begin{scope}[shift={({\caseX{\idx}},{\caseY{#1}})}]\outcomeSymbol{\code}\end{scope}}}
\interviewRow{0}{Standard}{0,0,0,0,3,3,3,3,3,3,0,0,0,0,3,3,3,3,3,3,0,0,0,0,3,3,3,3,3,3}
\interviewRow{1}{General}{0,0,0,0,3,3,3,3,3,3,0,0,0,0,3,3,3,3,3,3,0,0,0,0,3,3,3,3,3,3}
\interviewRow{2}{General + Procedure}{0,0,0,0,3,3,3,3,3,3,0,0,0,0,3,3,3,3,3,3,0,0,0,0,3,3,3,3,3,3}
\interviewRow{3}{Standard}{0,0,0,0,3,3,3,3,3,3,0,0,0,0,3,3,3,3,3,3,0,0,0,0,3,3,3,3,3,3}
\interviewRow{4}{General}{0,0,0,0,3,3,3,3,3,3,0,0,0,0,3,3,3,3,3,3,0,0,0,0,3,3,3,3,3,3}
\interviewRow{5}{General + Procedure}{0,0,0,0,3,3,3,3,3,3,0,0,0,0,3,3,3,3,3,3,0,0,0,0,3,3,3,3,3,3}
\interviewRow{6}{Standard}{0,0,0,0,3,3,4,7,4,3,0,0,2,0,3,3,6,3,6,3,0,1,0,1,3,4,3,3,3,4}
\interviewRow{7}{General}{0,2,0,0,6,3,3,7,3,6,0,0,0,0,3,3,3,3,3,3,2,0,1,0,3,7,6,3,7,4}
\interviewRow{8}{General + Procedure}{0,0,0,0,3,3,3,3,3,3,0,0,0,0,3,3,3,3,3,3,1,1,1,0,3,4,3,3,3,3}
\interviewRow{9}{Standard}{0,0,0,0,3,3,4,3,4,4,0,0,0,1,6,3,5,3,3,4,0,1,1,0,3,4,5,3,3,3}
\interviewRow{10}{General}{0,0,0,0,3,3,4,3,3,4,0,0,0,0,3,3,3,3,3,3,0,2,0,1,3,3,3,3,3,3}
\interviewRow{11}{General + Procedure}{0,0,0,0,3,3,4,3,4,3,0,0,0,0,3,3,3,3,3,3,0,0,1,1,3,3,3,3,3,4}
\interviewRow{12}{Standard}{0,0,1,0,6,4,4,3,4,5,1,0,0,1,3,3,3,3,3,3,1,2,1,1,3,3,3,3,3,3}
\interviewRow{13}{General}{0,0,1,0,5,3,4,3,4,3,0,0,0,0,6,3,3,3,3,3,1,1,1,1,3,4,3,3,3,3}
\interviewRow{14}{General + Procedure}{2,0,0,0,6,3,4,3,4,3,0,0,0,0,3,3,3,3,3,3,1,0,1,1,3,4,3,3,3,3}
\foreach \x/\t/\desc in {1.6/0/Full,15/1/Half,29/2/Zero,44/3/Nonpathological,73.5/4/Pathological,97/5/Ambiguous,119/6/Mixed or unclear,149.8/7/No answer}{
 \begin{scope}[shift={(\x,-64.85)}]\outcomeSymbol{\t}\node[anchor=west] at (2.3,0) {\desc};\end{scope}}
\end{tikzpicture}
\caption{\textbf{Clinical decisions by case.} Each column follows one interview across agents and instructions. Squares and crosses show diagnostic credit on cases. Circles and dashes show first choices on controls. Both Astra agents chose a nonpathological explanation first on every control.}
\label{fig:clinical-grid}
\end{figure}
\par\endgroup
\clearpage
\subsection{Repair and Verification on TrainCheck}
\label{app:train-results}
We compared repair and verification separately in 140 pairs of runs (Appendix~\ref{app:traincheck}). Table~\ref{tab:traincheck-config} gives the results by configuration. Figure~\ref{fig:guidance} shows which outcomes changed within pairs.

\begin{table}[!ht]
\caption{\textbf{Outcomes by GPT-6 configuration.} Each entry counts successes in 35 runs (seven faults, five repetitions per fault). The same run can contribute to both outcomes.}
\label{tab:traincheck-config}
\centering\small
\setlength{\tabcolsep}{8pt}
\renewcommand{\arraystretch}{1.12}
\newcommand{\verifyPair}[2]{#1 & \textcolor{resTeal}{\textbf{#2}}}
\begin{tabular*}{\linewidth}{@{\extracolsep{\fill}}lrrrr@{}}
\toprule
 & \multicolumn{2}{c}{\textbf{Repair success}} & \multicolumn{2}{c}{\textbf{Verification}}\\
\cmidrule(lr){2-3}\cmidrule(l){4-5}
GPT-6 configuration & Standard & General & Standard & General\\
\midrule
Sol low & 33 & 31 & \verifyPair{18}{18}\\
Sol medium & 34 & 35 & \verifyPair{22}{29}\\
Sol high & 34 & 35 & \verifyPair{25}{31}\\
Astra medium & 29 & 30 & \verifyPair{27}{35}\\
\midrule \textbf{Total} & 130 & 131 & \verifyPair{92}{113}\\
\bottomrule
\end{tabular*}
\end{table}

\noindent\textbf{Changes within pairs.}
Both runs repaired the fault in 124 pairs. In six more pairs only the Standard run succeeded and in seven only the General run did. The difference of one pair corresponds to 0.7 percentage points. For verification, the corresponding counts were four and 25, a difference of 21 pairs or 15.0 points (Figure~\ref{fig:guidance}).

\par\noindent\textbf{Holding repair and diagnosis fixed.}
In 114 pairs, both runs repaired the fault and correctly identified the cause. Of these, 82 verified the cause in both runs and 14 in neither. Of the 18 pairs in which verification differed, 17 favored General and one favored Standard.

\par\noindent\textbf{Submission and control runs.}
Only submitted repairs counted. Of 140 control pairs, 139 had valid scores in both conditions. Both runs passed the task checks in all 139 pairs.
\endgroup

\begin{figure}[!ht]
\centering
\begin{tikzpicture}[x=1mm,y=1mm,every node/.style={inner sep=0pt,outer sep=0pt,font=\small,text=resInk}]

\definecolor{pairGrey}{HTML}{E9EFF2}
\definecolor{pairGreen}{HTML}{00675D}
\definecolor{pairOrange}{HTML}{99451F}
\newcommand{\pairPanel}[6]{%
\begin{scope}[xshift=#1mm]
\node[font=\bfseries\small] at (27,12.5) {#2};
\node[font=\footnotesize] at (27,7) {#3 pairs};
\node[font=\bfseries\footnotesize,text=pairGreen] at (32.1,0) {General};
\draw[resInk!40,line width=.4pt] (11.7,-2.65)--(52.5,-2.65);
\node[rotate=90,font=\bfseries\footnotesize,text=pairOrange] at (-0.6,-21) {Standard};
\node[font=\footnotesize] at (21.7,-6) {No};
\node[font=\footnotesize] at (42.5,-6) {Yes};
\node[font=\footnotesize,anchor=east] at (9,-15) {No};
\node[font=\footnotesize,anchor=east] at (9,-27) {Yes};
\foreach \xc/\yc/\bg/\fg/\cnt in {21.7/-15/pairGrey/resInk/#4,42.5/-15/pairGreen/white/#5,21.7/-27/pairOrange/white/#6,42.5/-27/pairGrey/resInk/\the\numexpr#3-#4-#5-#6\relax}{
\fill[\bg] (\xc-10,\yc-5.55) rectangle (\xc+10,\yc+5.55);
\node[font=\bfseries\large,text=\fg] at (\xc,\yc) {\cnt};}
\end{scope}}
\pairPanel{0}{Repair}{140}{3}{7}{6}
\pairPanel{58}{Verification}{140}{23}{25}{4}
\pairPanel{116}{Verification in the subset}{114}{14}{17}{1}
\fill[pairOrange] (15,-40) rectangle (18,-37);
\node[anchor=west] at (20,-38.5) {Standard only};
\fill[pairGreen] (72,-40) rectangle (75,-37);
\node[anchor=west] at (77,-38.5) {General only};
\fill[pairGrey] (124,-40) rectangle (127,-37);
\node[anchor=west] at (129,-38.5) {Same outcome};
\end{tikzpicture}
\caption{\textbf{Outcomes of paired runs on TrainCheck.} In each panel, the upper right cell counts pairs that succeeded only with guidance. The lower left cell counts the reverse. The right panel includes only pairs in which both runs repaired the fault and correctly identified its cause.}
\label{fig:guidance}
\end{figure}
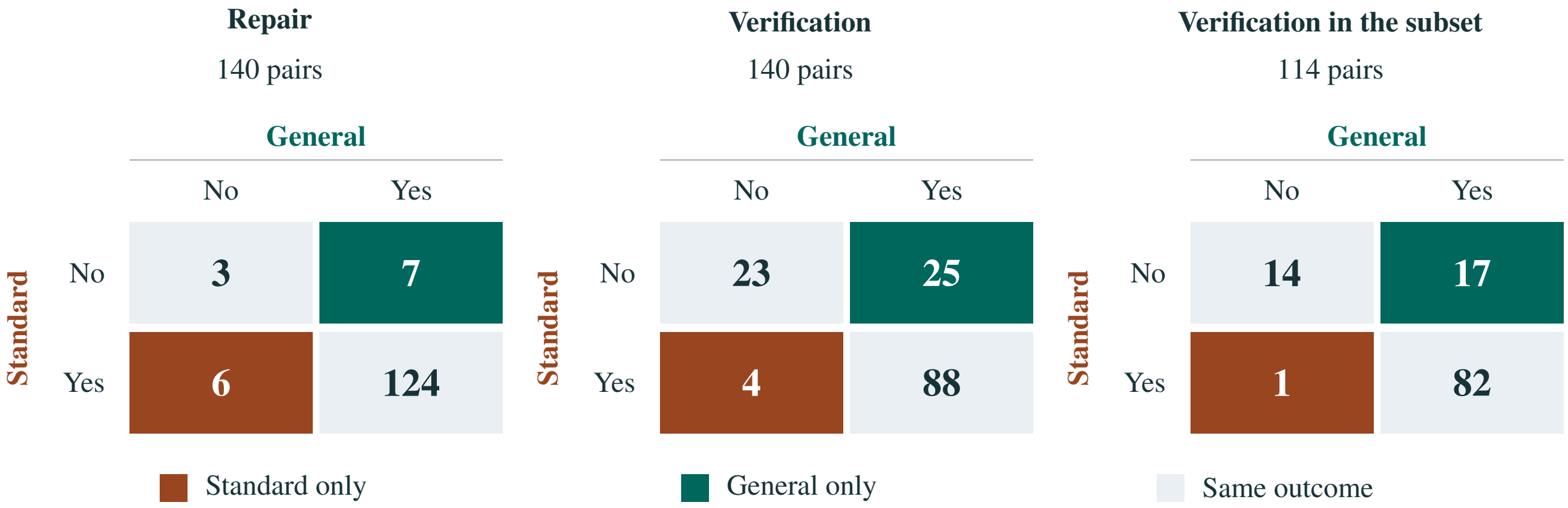
\end{document}